\documentclass{article}

\PassOptionsToPackage{numbers}{natbib}
\usepackage[preprint]{neurips_2026}

\usepackage[utf8]{inputenc}
\usepackage[T1]{fontenc}
\usepackage{graphicx}
\usepackage{xcolor}
\usepackage{amsfonts}
\usepackage{booktabs}
\usepackage{multirow}
\usepackage{subcaption}
\usepackage{nicefrac}
\usepackage{microtype}
\usepackage{url}
\usepackage{pifont}
\usepackage{amsmath}
\usepackage{amsthm}
\usepackage{amssymb}
\newtheorem{theorem}{Theorem}

\usepackage{placeins}
\usepackage{needspace}
\usepackage{hyperref}   %
\title{LAMP: Language-Modulated Geometric Preservation for Multi-Modal Object Re-Identification}

\author{%
  Shuying Li\textsuperscript{1}, Chao Su\textsuperscript{1}, Yongxiang Li\textsuperscript{3}, Peng Hu\textsuperscript{1}, Dezhong Peng\textsuperscript{1}, Yuan Sun\textsuperscript{2}\thanks{Corresponding author.}\\
  \normalsize\textsuperscript{1}College of Computer Science, Sichuan University, Chengdu, China\\
  \normalsize\textsuperscript{2}National Key Laboratory of Fundamental Algorithms and Models\\
  \normalsize for Engineering Numerical Simulation, Sichuan University, Chengdu, China\\
  \normalsize\textsuperscript{3}School of Computing and Artificial Intelligence,\\
  \normalsize Southwest Jiaotong University, Chengdu, China\\
  \normalsize\texttt{shuyingli223@gmail.com, suchao.ml@gmail.com, rhythmli.scu@gmail.com}\\
  \normalsize\texttt{penghu.ml@gmail.com, pengdz@scu.edu.cn, sunyuan\_work@163.com}
}

\begin{document}
\maketitle
\begin{abstract}

Multi-modal object Re-Identification (ReID) aims to achieve robust all-weather perception by leveraging complementary information across heterogeneous modalities. However, existing methods still suffer from limitations in both feature fusion and feature alignment.
In terms of feature fusion, most approaches assume equal importance across modalities and do not explicitly account for the quality differences among modalities in dynamic environments. As a result, the fused representations tend to be suboptimal and less discriminative in complex scenarios.
In terms of feature alignment, existing methods typically rely on point-wise feature matching while ignoring relational structures among samples, which may suppress discriminative information and introduce cross-modal inconsistencies.
To address these limitations, we propose LAMP, a unified framework that rethinks multi-modal interaction through language-modulated control and geometry-consistent alignment. We first adopt a Semantic-Assisted Feature Encoder (SAFE), which incorporates textual semantics into visual features to enhance local discriminative cues and provide more informative representations for subsequent processing.
Building upon this, the Language-Modulated Dynamic Routing (LMDR) module generates modality-aware gating signals prior to feature fusion, enabling the adaptive adjustment of modality weights under challenging conditions.
Furthermore, to address cross-modal inconsistencies, we introduce a Fused Geometric Prototype Alignment (FGPA) objective based on Fused Gromov-Wasserstein (FGW) optimal transport. Instead of enforcing strict point-wise alignment, FGPA establishes cross-modal consensus at the identity-level relational geometry, thereby preserving discriminative structures while mitigating inconsistencies across modalities.
LMDR improves the stability of multi-modal fusion, while FGPA enhances structural consistency in cross-modal alignment. Together, they improve the discriminative capability of the model. Extensive experiments on three multi-modal object ReID benchmarks demonstrate the effectiveness of our method.
The project repository is available at {\hypersetup{hidelinks}\url{https://github.com/lsyck123n/LAMP}}.
\end{abstract}
\clearpage

\section{Introduction}
\label{sec:intro}

Object Re-Identification, referred to as ReID, aims to retrieve images of the same identity across non-overlapping cameras~\cite{park2021learning,li2025robust}.
While single-modal ReID with visible imagery has achieved strong performance \cite{he2021transreid,zhang2021hat,ye2022survey,liu2021watching}, its robustness is still challenged by adverse conditions such as low illumination, flare, and complex backgrounds~\cite{li2024day}.
With advances in multi-modal learning~\cite{fengmultimodal,su2026nacd,Pu2026NOTO,su2026atch}, multi-modal object ReID has attracted increasing attention by leveraging complementary cues from heterogeneous spectra, typically visible, near-infrared, and thermal infrared images \cite{zheng2021pfnet,GAFNet_ICSP_2022,DENet_arxiv_2023,wang2024topreid,dong2025desanet}. Recent methods \cite{wang2024topreid,zhang2024magic,feng2025mfrnet,wan2025ugg,liu2026signal} mainly focus on designing interaction, selection, or fusion mechanisms to aggregate multi-modal representations and narrow modality gaps.
Despite recent progress, existing methods still suffer from fundamental limitations in handling modality variability. In real-world scenarios, the quality of each modality is inherently sample-dependent. Factors such as illumination changes, occlusion, and sensor noise can significantly degrade the quality of certain modalities, while missing modalities further limit the available information~\cite{DENet_arxiv_2023,feng2025mdreid,Chen2026}. However, many approaches implicitly assume that all modalities contribute equally or rely on static fusion strategies, which fail to adapt to such dynamic variations and may result in suboptimal representations.

\begin{figure}[ht]
\centerline{\includegraphics[width=1.0\linewidth]{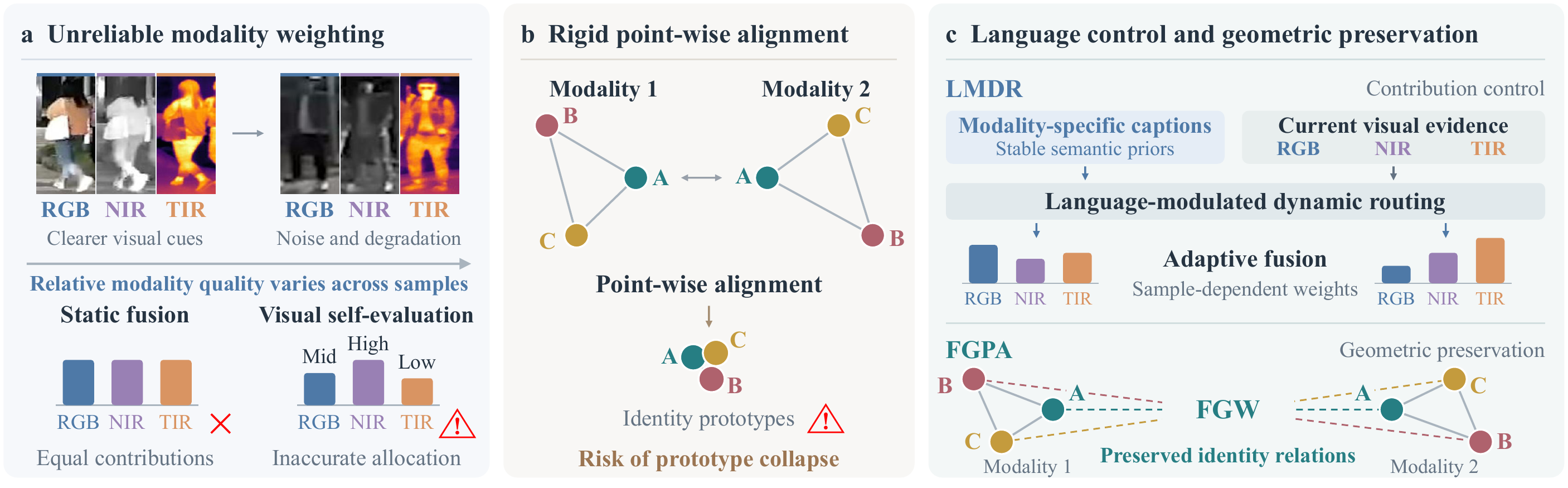}} %
    \caption{Motivation of LAMP. Panels a and b illustrate unreliable contribution allocation under varying modality quality and the risk of distorted identity relations under point-wise matching. Panel c presents language-modulated routing and FGW-based prototype alignment.}
    \label{fig:intro}
\end{figure}

To address this issue, several works~\cite{wang2025demo,feng2025mfrnet} attempt to introduce dynamic fusion mechanisms that adjust modality contributions based on visual features. While these methods improve flexibility, they often rely on self-evaluation within the visual domain, making them vulnerable when visual evidence is severely corrupted. Consequently, the fusion process remains unreliable in challenging conditions where accurate modality assessment is most needed.

Recently, language descriptions have been incorporated into multi-modal ReID frameworks to provide high-level semantic information. Existing text-guided methods~\cite{wang2025idea,li2025next} inject semantics into visual representations or modulate local feature sampling, with language primarily guiding visual representation learning. Language therefore plays a passive role and does not directly influence the visual modality fusion decision process. In contrast, we argue that language provides stable, high-level semantic priors that can serve as an effective control signal for modality fusion. Unlike visual features, which may be degraded or ambiguous, language descriptions capture global semantic attributes that remain relatively invariant across conditions. This property makes language particularly suitable for regulating fusion in a sample-adaptive manner.

Based on this observation, we propose a Language-Modulated Geometric Preservation (LAMP) framework, which introduces language as an explicit control signal to dynamically govern cross-modal fusion. Specifically, we design a Language-Modulated Dynamic Routing (LMDR) mechanism that adaptively assigns weights to different modalities based on semantic cues, enabling robust sample-wise fusion under varying modality quality. To further improve the discriminability of modality-specific representations, we adopt a Semantic-Assisted Feature Encoder (SAFE) module, which refines visual features using language-guided semantic priors before fusion. Additionally, we propose a Fused Geometric Prototype Alignment (FGPA) objective to enforce structural consistency across modalities in the embedding space.

\Needspace{4\baselineskip}
In summary, the main contributions of the proposed LAMP are as follows:
\begin{itemize}
    \item We propose LAMP, a unified framework that addresses dynamic modality degradation through language-modulated modality control and cross-modal geometric misalignment through geometry-consistent alignment.
    \item A Language-Modulated Dynamic Routing module is introduced to use modality-specific textual semantics as explicit gating signals to recalibrate heterogeneous visual modalities.
    \item We design the Fused Geometric Prototype Alignment to perform structure-preserving prototype alignment via FGW, preserving identity-level relational geometry across modalities.
    \item Extensive experiments on standard multi-modal object ReID benchmarks, along with detailed ablation studies, demonstrate the effectiveness of the proposed approach.
\end{itemize}

\section{Related Work}
\subsection{Multi-Modal Object Re-Identification}
Multi-modal object Re-Identification~\cite{li2020msvrc,wang2022ieee,Unicat_arxiv_2023,wang2025mambapro} leverages complementary spectra such as RGB, near-infrared, and thermal infrared to improve robustness under illumination changes, occlusion, background interference, and sensor noise.
Early approaches~\cite{wang2024topreid,wang2025demo} primarily focus on designing effective interaction and aggregation mechanisms to construct reliable multi-modal representations. While these methods achieve promising results, they often rely on static or globally learned fusion strategies, which are insufficient to handle the dynamic variability of modality quality across samples.
To address this limitation, recent works explore dynamic fusion mechanisms that adaptively adjust modality contributions. Mixture-of-experts frameworks \cite{wang2025demo,feng2025mfrnet} decouple modality-shared and modality-specific factors by routing features to specialized experts. Although these approaches improve flexibility, they typically rely on self-evaluation within the visual domain, making them sensitive to corrupted or ambiguous inputs.

Recently, language semantics has been introduced into object Re-Identification~\cite{su2026ccl,deng2025decoupled,tan2024harnessing}. Vision-language pretraining provides transferable semantic priors~\cite{radford2021clip,li2023clipreid,yang2024pedestrian}. IDEA~\cite{wang2025idea} uses modality prefixes and InverseNet to inject inverted textual semantics into visual representation learning, followed by cooperative deformable aggregation. NEXT~\cite{li2025next} uses fine-grained descriptions to modulate semantic experts that sample identity-relevant local features, alongside structural experts with shared context. Despite their effectiveness, language in these methods mainly plays a passive role and does not directly influence the \mbox{multi-modal fusion decision process}.

In contrast, our work presents a fundamentally different paradigm by treating language as an explicit control signal for adaptive fusion. Rather than passively enhancing representations~\cite{wang2025idea,li2025next,li2025icpl}, language actively modulates fusion through a dynamic routing mechanism, enabling sample-wise adaptation to varying modality quality. This explicit semantic control provides a more robust solution for multi-modal perception under challenging conditions.

\subsection{Optimal Transport for Structure-Preserving Alignment}
Optimal transport \cite{villani2008optimal} provides a principled formulation to match distributions by minimizing transportation cost. With entropic regularization \cite{cuturi2013sinkhorn,peyre2019computational,li2024unsupervised,chen2020graph}, it efficiently characterizes distribution discrepancy in a geometry-aware manner, widely benefiting domain alignment by mitigating brittle one-to-one constraints \cite{courty2017jdot}. 
For scenarios where absolute feature matching is unreliable, Gromov-Wasserstein~\cite{memoli2011gw} compares intra-domain pairwise relations rather than absolute coordinates. Fused Gromov-Wasserstein~\cite{vayer2020fused} combines cross-domain feature costs with discrepancies between these relational structures. Feature-only transport does not explicitly constrain identity neighborhoods, while structure-only matching may confuse identities with similar geometry.

However, alignment in multi-modal object ReID is typically modeled via rigid point-wise matching~\cite{zhang2024magic,li2025icpl,liu2026signal}. When modalities exhibit varying degrees of degradation, such forced overlaps overly suppress modality-specific fine-grained details and leave high-quality features vulnerable to reverse pollution by corrupted modalities. This directly motivates our Fused Geometric Prototype Alignment (FGPA). By formulating alignment as an FGW problem, we establish cross-modal consensus at the identity-level relational geometry. This preserves fine-grained \mbox{discriminative} cues while using high-quality modalities as stable anchors to guide deep feature mining \mbox{in degraded spectra}.

\section{Method}
\label{Methods}
\begin{figure*}[ht]
\centerline{\includegraphics[width=1.0\linewidth]{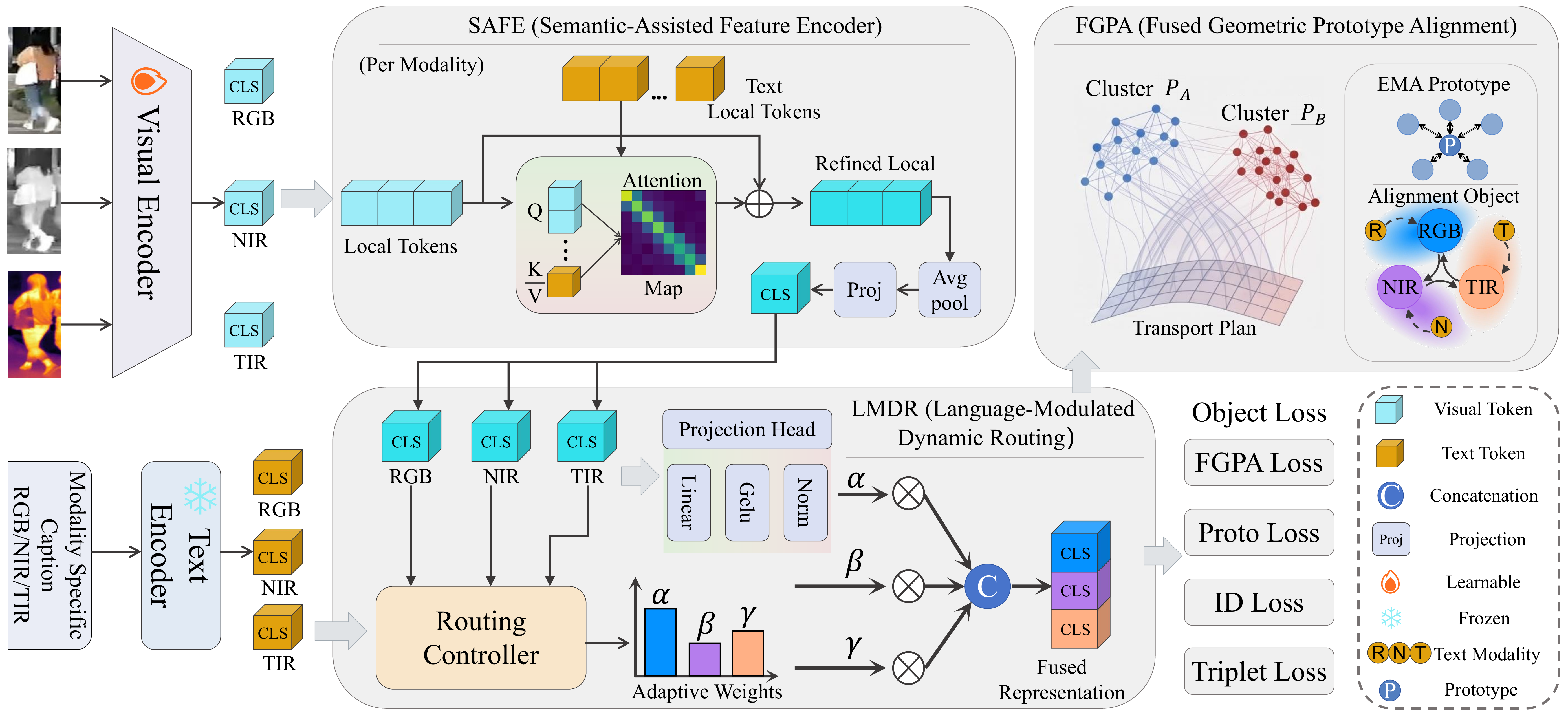}}
    \caption{ The pipeline of the proposed LAMP. First, the Semantic-Assisted Feature Encoder (SAFE) obtains discriminative representations by integrating textual clues into visual local features. Next, the Language-Modulated Dynamic Routing (LMDR) treats text as a query to generate dynamic routing weights, allowing the model to adaptively balance contributions from RGB, NIR, and TIR modalities based on semantic context. Additionally, the Fused Geometric Prototype Alignment (FGPA) module constrains the model by minimizing the structural discrepancy between cross-modal prototypes via optimal transport, aiming for geometry-consistent alignment.}
    \label{fig:framework}
\end{figure*}

LAMP consists of three components, namely Semantic-Assisted Feature Encoder (SAFE), Language-Modulated Dynamic Routing (LMDR), and Fused Geometric Prototype Alignment (FGPA), as illustrated in Figure~\ref{fig:framework}. Given tri-modal images and modality-specific descriptions, SAFE refines local visual features with textual semantics, LMDR adaptively routes heterogeneous modalities under varying quality conditions, and FGPA preserves cross-modal geometric consistency through structure-aware alignment. Together, these components learn robust \mbox{fused identity representations}.

\subsection{Semantic-Assisted Feature Encoder}
Let $\mathcal{M}=\{R,N,T\}$ denote the RGB, NIR, and TIR modalities. For each modality $m\in\mathcal{M}$, given an image $I^{m}$ and a description $S^{m}$, we extract their tokenized representations. The visual encoder extracts a global feature $\mathbf{g}^{m} \in \mathbb{R}^{d}$ and $N_p$ local patch tokens $\mathbf{V}^{m} \in \mathbb{R}^{N_p \times d}$. Similarly, the text encoder outputs a global text feature $\mathbf{t}^{m} \in \mathbb{R}^{d}$ and $L$ word tokens $\mathbf{T}^{m} \in \mathbb{R}^{L \times d}$. 
Discriminative cues often lie in local parts, while background clutter or modality artifacts overwhelm token responses. To address this, visual patch tokens actively query text tokens to refine local evidence using attribute-level semantics. Concretely, we update the visual patch tokens via \mbox{multi-head cross-attention (MHA)}:
\begin{equation}
\label{eq:safe_ca}
\widetilde{\mathbf{V}}^{m}=
\mathrm{LN}\Big(
\mathbf{V}^{m}+
\mathrm{MHA}(\mathbf{V}^{m},\mathbf{T}^{m},\mathbf{T}^{m})
\Big),
\end{equation}
where $\mathrm{LN}(\cdot)$ is layer normalization \cite{ba2016layer}. This selective interaction allows each patch to aggregate words that are relevant to appearance.
Furthermore, to propagate these refined local semantics globally, we concatenate the spatially pooled patch tokens with the original global feature:
\begin{equation}
\label{eq:safe_global_update}
\mathbf{z}^{m} = \phi_{m}\Big(\big[\mathbf{g}^{m} ; \mathrm{Pool}(\widetilde{\mathbf{V}}^{m})\big]\Big).
\end{equation}
Here, $\mathrm{Pool}(\cdot)$ denotes spatial average pooling, and $\phi_{m}(\cdot)$ is a modality-specific projection head yielding the feature $\mathbf{z}^{m} \in \mathbb{R}^{d}$. This local-to-global propagation preserves fine-grained identity cues. 

\Needspace{8\baselineskip}
\subsection{Language-Modulated Dynamic Routing}
Conventional approaches~\cite{wang2024topreid,wang2025idea,feng2025mfrnet} often adopt static or visually dominated fusion strategies, overlooking that modality quality varies dynamically across environments. As a result, a fusion strategy that is effective for one sample can become unreliable when a modality is degraded by illumination, sensor noise, or low contrast. Some prior approaches~\cite{wang2025demo} compute fusion weights mainly from visual evidence, which can be fragile when visual representations are corrupted. Therefore, we treat language as an explicit control signal, providing stable semantic priors to guide fusion decisions.

We first allow each modality-specific global token to retrieve complementary evidence from all local tokens at the token level. Specifically, we concatenate the local tokens from the three modalities into a shared pool $\mathbf{V}^{\mathrm{all}}=[\widetilde{\mathbf{V}}^{R};\widetilde{\mathbf{V}}^{N};\widetilde{\mathbf{V}}^{T}] \in \mathbb{R}^{3N_p \times d}$. For each modality $m$, we refine its global representation by attending to $\mathbf{V}^{\mathrm{all}}$ as follows:
\begin{equation}
\label{eq:lmdr_completion}
\bar{\mathbf{z}}^{m} = \mathrm{LN}\Big(\mathbf{z}^{m} + \mathrm{MHA}(\mathbf{z}^{m},\mathbf{V}^{\mathrm{all}},\mathbf{V}^{\mathrm{all}})\Big).
\end{equation}
This step enriches each modality with cross-modal context while avoiding premature collapse into a single global embedding. As a result, the subsequent dynamic routing module makes its decision based on more complete modality information.

Next, we perform language-conditioned semantic modulation by learning a channel-wise gate conditioned on the completed visual feature and the modality text embedding:
\begin{equation}
\label{eq:lmdr_gate}
\begin{aligned}
\widehat{\mathbf{z}}^{m} = \bar{\mathbf{z}}^{m}+\alpha\cdot\,\Bigl(\bar{\mathbf{z}}^{m}\odot \sigma\bigl(\mathrm{MLP}([\bar{\mathbf{z}}^{m};\mathbf{t}^{m}])\bigr)\Bigr),
\end{aligned}
\end{equation}
where $\sigma(\cdot)$ is the sigmoid function, $\odot$ is the element-wise product, and $\alpha$ is a learnable scalar. This modulation uses semantic priors to suppress nuisance dimensions and highlight identity-related responses, improving routing stability under degraded modalities.

After semantic modulation, we compute sample-adaptive routing weights to fuse modalities.
We aggregate tri-modal text features into a single controller query $\mathbf{q} \in \mathbb{R}^{d}$:
\begin{equation}
\label{eq:lmdr_textquery}
\mathbf{q}=\mathrm{LN}\Big(\rho\big([\mathbf{t}^{R};\mathbf{t}^{N};\mathbf{t}^{T}]\big)\Big),
\end{equation}
where $\rho(\cdot)$ denotes a linear projection. We then compute the adaptive routing scores by matching this textual query with individual modality features via dot-product attention:
\begin{equation}
\label{eq:lmdr_weights}
\begin{aligned}
s^{m} &= \frac{\langle \mathbf{q}\mathbf{W}_{q}, \widehat{\mathbf{z}}^{m}\mathbf{W}_{k} \rangle}{\sqrt{d}}, \qquad &
w^{m} &= \frac{\exp(s^{m})}{\sum_{u\in\mathcal{M}}\exp(s^{u})}.
\end{aligned}
\end{equation}
Here, $\mathbf{W}_{q} \in \mathbb{R}^{d \times d}$ and $\mathbf{W}_{k} \in \mathbb{R}^{d \times d}$ are learnable projection matrices. The softmax-normalized weights $w^{m} \in \mathbb{R}^{1}$ represent sample-wise modality contributions. Subsequently, each feature is projected to form the fused representation via weighted concatenation:
\begin{equation}
\label{eq:lmdr_fused}
\mathbf{F}=
\big[w^{R}\,\bar{\mathbf{f}}^{R};\; w^{N}\,\bar{\mathbf{f}}^{N};\; w^{T}\,\bar{\mathbf{f}}^{T}\big],
\end{equation}
where $\bar{\mathbf{f}}^{m}=\eta_{m}(\widehat{\mathbf{z}}^{m}) \in \mathbb{R}^{d}$ and $\eta_{m}(\cdot)$ is a lightweight projection head.
This weighted fusion allows the controller to adaptively adjust modality weights while preserving specific cues. 

\subsection{Fused Geometric Prototype Alignment}
While language-modulated routing improves fusion robustness, cross-modal representations may still lie in heterogeneous metric spaces~\cite{su2025dica}. In this setting, relative identity relations, such as inter-class margins and neighborhood structures, are often more stable than absolute feature coordinates~\cite{vayer2020fused}. However, point-wise alignment may over-constrain modality-specific representations and distort discriminative geometry under modality degradation. To address this issue, we introduce Fused Geometric Prototype Alignment (FGPA), which performs prototype-level structure-preserving alignment based on entropic Fused Gromov-Wasserstein (FGW) optimal transport.

Given a mini-batch of modality-specific global features $\mathbf{f}_i^m\in \mathbb{R}^{d}$, let $K$ denote the number of active identity classes in the current batch. For each modality $m\in\mathcal{M}$ and active class $c$, we compute a batch-level prototype $\mathbf{p}_c^m \in \mathbb{R}^{d}$ and update a global EMA prototype buffer~\cite{he2020momentum}:
\begin{equation}
\label{eq:proto_batch_ema}
\begin{aligned}
\mathbf{p}^{m}_{c} &=
\mathrm{Norm}\!\left(
\frac{1}{|\mathcal{B}_{c}|}\sum_{i\in\mathcal{B}_{c}}{\mathbf{f}}^{m}_{i}
\right), \qquad &
\mathbf{u}^{m}_{c} &\leftarrow
\mathrm{Norm}\!\left(
\mu\,\mathbf{u}^{m}_{c}+(1-\mu)\,\mathbf{p}^{m}_{c}
\right),
\end{aligned}
\end{equation}
where $\mathcal{B}_{c}$ denotes the set of samples belonging to class $c$, $\mathbf{u}^{m}_{c}$ is the EMA prototype, $\mu$ is the momentum coefficient, and $\mathrm{Norm}(\cdot)$ denotes $L_2$-normalization. The EMA buffer helps stabilize prototype geometry across mini-batches, which benefits transport-based matching.

To align relational structures across modalities, let $\mathbf{X}=\{\mathbf{x}_{i}\}_{i=1}^{K}$ and $\mathbf{Y}=\{\mathbf{y}_{j}\}_{j=1}^{K}$ denote two sets of normalized prototypes from two modalities. We define the cross-modal feature cost $\mathbf{A}\in\mathbb{R}^{K\times K}$ and the intra-modality distance matrices $\mathbf{D}^{\mathbf{X}},\mathbf{D}^{\mathbf{Y}}\in\mathbb{R}^{K\times K}$ as:
\begin{equation}
\label{eq:fgpa_costs}
\begin{aligned}
\mathbf{A}_{ij} &= \|\mathbf{x}_{i}-\mathbf{y}_{j}\|_{2}^{2}, \qquad
\mathbf{D}^{\mathbf{X}}_{ik} = \|\mathbf{x}_{i}-\mathbf{x}_{k}\|_{2}^{2}, \qquad
\mathbf{D}^{\mathbf{Y}}_{jl} = \|\mathbf{y}_{j}-\mathbf{y}_{l}\|_{2}^{2}.
\end{aligned}
\end{equation}
Here, $\mathbf{A}$ measures the absolute cross-modal feature discrepancy, while $\mathbf{D}^{\mathbf{X}}$ and $\mathbf{D}^{\mathbf{Y}}$ encode identity-level relational geometry within each modality.

We then formulate prototype alignment as an entropic FGW problem. Assuming uniform class mass, we seek a transport coupling matrix $\mathbf{T}$ between the two prototype sets. Letting $\mathbf{1}$ denote a $K$-dimensional all-one vector, the feasible set is defined as follows:
\begin{equation}
\label{eq:ot_feasible}
\mathcal{U}=
\Big\{\mathbf{T}\in \mathbb{R}_{+}^{K \times K} \mid
\mathbf{T}\mathbf{1}=\frac{1}{K}\mathbf{1},\
\mathbf{T}^{\top}\mathbf{1}=\frac{1}{K}\mathbf{1}
\Big\}.
\end{equation}
The entropic FGW discrepancy between two prototype sets is defined as follows:
\begin{equation}
\label{eq:fgw_obj}
\begin{aligned}
d_{\mathrm{FGW}}^{\varepsilon}(\mathbf{X},\mathbf{Y})
=
\min_{\mathbf{T}\in\mathcal{U}}\;
&(1-\gamma)\langle \mathbf{T},\mathbf{A}\rangle
+\gamma
\sum_{i,k,j,l=1}^{K}
\left(
\mathbf{D}^{\mathbf{X}}_{ik}
-
\mathbf{D}^{\mathbf{Y}}_{jl}
\right)^{2}
\mathbf{T}_{ij}\mathbf{T}_{kl}
-\varepsilon\mathcal{H}(\mathbf{T}),
\end{aligned}
\end{equation}
where $\gamma\in[0,1]$ balances feature-level transport and structure-level matching, $\varepsilon$ is the entropy regularization coefficient, and $\mathcal{H}(\mathbf{T})=-\sum_{i,j}\mathbf{T}_{ij}\log \mathbf{T}_{ij}$ denotes the entropy term. The entropic regularization enables a Sinkhorn-style \cite{cuturi2013sinkhorn} iterative approximation.

FGPA contains two complementary alignment objectives. Let $\mathcal{E}=\{(R,N),(R,T),(N,T)\}$ denote all visual modality pairs. We denote batch visual prototypes as $\mathbf{P}^{m}=\{\mathbf{p}^{m}_{c}\}_{c=1}^{K}$, EMA visual prototypes as $\mathbf{U}^{m}=\{\mathbf{u}^{m}_{c}\}_{c=1}^{K}$, and batch text prototypes as $\mathbf{P}^{m}_{\mathrm{text}}$, which are obtained by averaging text embeddings within each active class. The alignment objectives are formalized as:
\begin{equation}
\label{eq:fgpa_align_terms}
\begin{aligned}
\mathcal{L}_{vv} &=
\sum_{(m,n)\in\mathcal{E}}
d_{\mathrm{FGW}}^{\varepsilon}(\mathbf{P}^{m},\mathbf{P}^{n}), \qquad
\mathcal{L}_{tv} =
\sum_{m\in\mathcal{M}}
d_{\mathrm{FGW}}^{\varepsilon}(\mathbf{P}^{m}_{\mathrm{text}},\mathbf{U}^{m}).
\end{aligned}
\end{equation}
The visual-visual term $\mathcal{L}_{vv}$ aligns batch-level visual prototypes to harmonize identity geometry across diverse spectra without relying on a fixed anchor. To counter geometric drift under severe modality degradation, $\mathcal{L}_{tv}$ aligns batch text prototypes to stable EMA visual prototypes, injecting identity-level semantic anchors to stabilize the coupling. Relying solely on $\mathcal{L}_{tv}$ may not fully harmonize distinct visual geometries, whereas optimizing only $\mathcal{L}_{vv}$ lacks a stable semantic reference under heavy degradation. Therefore, we integrate these complementary components into \mbox{an alignment objective}:
\begin{equation}
\label{eq:fgpa_total}
\mathcal{L}_{\mathrm{FGPA}} = \mathcal{L}_{vv} + \mathcal{L}_{tv}.
\end{equation}
By aligning identity prototypes through feature-aware and structure-aware transport, FGPA preserves discriminative inter-class relations and improves cross-modal consistency.

\subsection{Objective Function}
Following standard multi-modal ReID protocols~\cite{wang2025idea,wang2024topreid}, we apply composite supervision to the fused representation $\mathbf{F}\in\mathbb{R}^{3d}$ and the concatenated modality-specific representation $\mathbf{Z}=[\mathbf{z}^{R};\mathbf{z}^{N};\mathbf{z}^{T}]\in\mathbb{R}^{3d}$. The supervision consists of the identity classification loss $\mathcal{L}_{\mathrm{ID}}$ and the triplet loss $\mathcal{L}_{\mathrm{Tri}}$~\cite{hermans2017defense}.
Specifically, $\mathcal{L}_{\mathrm{ID}}$ incorporates label smoothing~\cite{szegedy2016rethinking} to ensure class separability, while $\mathcal{L}_{\mathrm{Tri}}$ employs hard sample mining to impose strict metric constraints.
The ReID supervision is formulated as:
\begin{equation}
\label{eq:reid_loss}
\mathcal{L}_{\mathrm{ReID}}= \mathcal{L}_{\mathrm{ID}}+\mathcal{L}_{\mathrm{Tri}}.
\end{equation}

To further regularize the fused representations, we introduce an auxiliary contrastive prototype loss. Compared to individual instances, class prototypes provide a more stable reference for feature learning. Following the InfoNCE framework~\cite{oord2018representation,he2020momentum}, this objective contrasts fused sample features against global class representations:
\begin{equation}
\label{eq:proto_loss}
\mathcal{L}_{\mathrm{Proto}} = -\frac{1}{|\mathcal{B}|} \sum_{i \in \mathcal{B}} \log \frac{\exp(\mathbf{f}_i^\top \mathbf{v}_{y_i} / \tau)}{\sum_{c=1}^{C} \exp(\mathbf{f}_i^\top \mathbf{v}_c / \tau)},
\end{equation}
where $\mathbf{f}_i$ denotes the $L_2$-normalized global fused feature of the $i$-th sample in batch $\mathcal{B}$ with ground-truth label $y_i$. $\mathbf{v}_c$ defines the global representation for class $c$ maintained via momentum across all $C$ identity classes. $\tau$ serves as the temperature hyperparameter.

Finally, integrating the geometric alignment constraint, the total objective function is defined as:
\begin{equation}
\label{eq:total_loss}
\mathcal{L}=\mathcal{L}_{\mathrm{ReID}} + \lambda_{p}\mathcal{L}_{\mathrm{Proto}} + \lambda_{f}\mathcal{L}_{\mathrm{FGPA}},
\end{equation}
where $\lambda_{p}$ and $\lambda_{f} $ are hyper-parameters balancing the auxiliary supervision.

\section{Experiments}
\label{Experiments}

\subsection{Datasets and Evaluation Protocols}

\noindent\textbf{Datasets.} 
The generalization capability of our proposed method is evaluated on three heterogeneous multi-modal benchmarks, namely RGBNT201~\cite{zheng2021pfnet}, RGBNT100~\cite{li2020msvrc}, and MSVR310~\cite{zheng2023ccnet}. Following the advanced text-augmentation protocol established in IDEA~\cite{wang2025idea}, we utilize dataset versions enriched with detailed semantic descriptions.
Specifically, for the task of person re-identification, \textbf{RGBNT201} is employed, which contains 4,787 aligned RGB, NIR, and TIR image triplets captured from 201 distinct identities. This dataset is complemented by 14,361 fine-grained textual annotations, averaging 35.4 characters in length and describing up to 8 discriminative attributes.
Regarding vehicle retrieval, we utilize the large-scale \textbf{RGBNT100} dataset, comprising 17,250 image triplets and 51,750 corresponding textual descriptions. These annotations average 56.3 characters in length and characterize 6 key vehicle attributes.
To further verify our model's robustness on rigid objects, we also include \textbf{MSVR310}, a dataset consisting of 2,087 triplets and 6,261 captions. These descriptions possess an average length of 56.1 characters and cover 6 semantic attributes, thereby ensuring a diverse evaluation landscape.

\noindent\textbf{Evaluation Protocols.}
We adopt the standard Cumulative Matching Characteristics (CMC) and mean Average Precision (mAP) as our primary evaluation metrics. To measure matching accuracy at different retrieval depths, we report the CMC scores at Rank-1, Rank-5, and Rank-10.

\subsection{Implementation Details}
We utilize the pre-trained CLIP~\cite{radford2021clip} visual and textual encoders as the backbone architecture.
Input images from the RGBNT201 dataset are resized to $256 \times 128$, while those from the RGBNT100 and MSVR310 benchmarks are adjusted to $128 \times 256$.
During the training phase, standard data augmentation techniques including random horizontal flipping, random cropping, and random erasing~\cite{zhong2020random} are applied.
The model is implemented with PyTorch on a single NVIDIA GeForce RTX 4090 GPU.
We employ the Adam optimizer for 50 epochs.
The initial learning rate is set to $3.5 \times 10^{-4}$, with the visual encoder backbone fine-tuned at a reduced rate of $5 \times 10^{-6}$.
For batch construction, 
we randomly sample 8 instances per identity for person re-identification and 16 instances per identity for vehicle re-identification.
Consequently, the batch size is configured to 64 for RGBNT201 and MSVR310, and 128 for RGBNT100.
Regarding the proposed method specifics, the momentum coefficient $\mu$ for the prototype update is fixed at 0.9, while $\gamma$ and $\tau$ are set to 0.5 and 0.05, respectively.

\subsection{Comparisons with State-of-the-Art Methods}
\label{SOTA_Comparison}
\begin{table}[htbp]
\centering
\caption{Performance comparison on RGBNT201, RGBNT100, and MSVR310. The highest and second highest results are shown in \textbf{bold} and \underline{underline}, respectively. $\dagger$ denotes methods using the IDEA captions. CLIP denotes the pretrained backbone and does not imply the use of image captions.}
\label{tab:sota_comparison}
\setlength{\tabcolsep}{5pt}
\resizebox{\linewidth}{!}{
\begin{tabular}{c@{\hspace{4pt}}c c c cccc cc cc}
\toprule
\multirow{2}{*}{} & \multirow{2}{*}{\textbf{Methods}} & \multirow{2}{*}{\textbf{Backbone}} & \multirow{2}{*}{\textbf{Publication}} & \multicolumn{4}{c}{\textbf{RGBNT201}} & \multicolumn{2}{c}{\textbf{RGBNT100}} & \multicolumn{2}{c}{\textbf{MSVR310}} \\
\cmidrule(lr){5-8} \cmidrule(lr){9-10} \cmidrule(lr){11-12}
& & & & \textbf{mAP} & \textbf{R-1} & \textbf{R-5} & \textbf{R-10} & \textbf{mAP} & \textbf{R-1} & \textbf{mAP} & \textbf{R-1} \\
\midrule

\multirow{3}{*}{\rotatebox[origin=c]{90}{Single}}
& MUDeep~\cite{qian2017multi}      & CNN  & ICCV17   & 23.8 & 19.7 & 33.1 & 44.3 & -    & -    & -    & -    \\
& CAL~\cite{rao2021counterfactual} & CNN  & ICCV21   & 27.6 & 24.3 & 36.5 & 45.7 & -    & -    & -    & -    \\
& PCB~\cite{sun2018beyond}         & CNN  & ECCV18   & 32.8 & 28.1 & 37.4 & 46.9 & 57.2 & 83.5 & 23.2 & 42.9 \\

\midrule

\multirow{17}{*}{\rotatebox[origin=c]{90}{Multi}}
& HAMNet~\cite{li2020msvrc}        & CNN  & AAAI20   & 27.7 & 26.3 & 41.5 & 51.7 & 74.5 & 93.3 & 27.1 & 42.3 \\
& PFNet~\cite{zheng2021pfnet}      & CNN  & AAAI21   & 38.5 & 38.9 & 52.0 & 58.4 & 68.1    & 94.1    & 23.5    & 37.4    \\
& IEEE~\cite{wang2022ieee}         & CNN  & AAAI22    & 47.5 & 44.4 & 57.1 & 63.6 & 61.3    & 87.8    & 21.0    & 41.0    \\
& DENet~\cite{DENet_arxiv_2023}    & CNN  & arXiv23  & 42.4 & 42.2 & 55.3 & 64.5 & -    & -    & -    & -    \\
& TIENet~\cite{Yang2025}    & CNN  & TNNLS25  & 54.5 & 54.4 & 66.3 & 77.1 & -    & -    & -    & -    \\
& UniCat~\cite{Unicat_arxiv_2023}  & ViT  & NeurIPSW23  & 57.0 & 55.7 & -    & -    & 79.4 & 96.2 & -    & -    \\
& HTT~\cite{HTT_AAAI_2024}         & ViT  & AAAI24   & 71.1 & 73.4 & 83.1 & 87.3 & -    & -    & -    & -    \\
& TOP-ReID~\cite{wang2024topreid}  & ViT  & AAAI24   & 72.3 & 76.6 & 84.7 & 89.4 & 81.2 & 96.4 & 35.9 & 44.6 \\
& EDITOR~\cite{zhang2024magic}     & ViT  & CVPR24   & 66.5 & 68.3 & 81.1 & 88.2 & 82.1 & 96.4 & 39.0 & 49.3 \\
& RSCNet~\cite{RSCNet_TCSVT_2024}  & ViT  & TCSVT25  & 68.2 & 72.5 & -    & -    & 82.3 & 96.6 & 39.5 & 49.6 \\
& DESANet~\cite{dong2025desanet}   & ViT  & TIP25  & 74.6 & 77.6 & 87.1 & 91.3 & 82.1 & 97.4 & 39.2 & 47.8 \\
& MambaPro~\cite{wang2025mambapro} & CLIP & AAAI25  & 78.9 & 83.4 & 89.8 & 91.9 & 83.9 & 94.7 & 47.0 & 56.5 \\
& DeMo~\cite{wang2025demo}         & CLIP & AAAI25   & 79.0 & 82.3 & 88.8 & 92.0 & 86.2 & \underline{97.6} & 49.2 & 59.8 \\
& IDEA$^{\dagger}$~\cite{wang2025idea}         & CLIP & CVPR25  & 80.2 & 82.1 & 90.0 & 93.3 & 87.2 & 96.5 & 47.0 & 62.4 \\
& MFRNet~\cite{feng2025mfrnet}     & CLIP & ICML25  & \underline{80.7} & 83.6 & \underline{91.9} & \underline{94.1} & \underline{88.2} & 97.4 & 50.6 & 64.8 \\
& Signal~\cite{liu2026signal}      & CLIP & AAAI26  & 80.3 & \underline{85.2} & 91.4 & 93.7 & 86.3 & \underline{97.6} & \underline{53.6} & \underline{71.9} \\
& LAMP$^{\dagger}$                 & CLIP & Ours      & \textbf{84.2} & \textbf{87.6} & \textbf{92.8} & \textbf{94.7} & \textbf{89.4} & \textbf{98.7} & \textbf{59.5} & \textbf{74.6} \\
\bottomrule
\end{tabular}
}
\end{table}

\noindent\textbf{Evaluation on Standard Benchmarks.}
The overall effectiveness of LAMP is demonstrated through comprehensive comparisons with prior competitive methods on three multi-modal ReID benchmarks, as summarized in Table~\ref{tab:sota_comparison}. On the person ReID dataset RGBNT201, our framework achieves 84.2\% mAP and 87.6\% Rank-1. Notably, it outperforms the text-guided IDEA baseline by a 4.0\% mAP margin, confirming that our language-modulated dynamic routing extracts more effective semantic control from the same textual descriptions. Furthermore, on the large-scale vehicle benchmark RGBNT100, it surpasses MFRNet by 1.3\% in Rank-1, while establishing a competitive result on MSVR310 with 59.5\% mAP. These results show that our geometry-consistent strategy preserves identity-level structural relations and improves cross-modal discriminability.

\begin{table*}[t] %
\centering
\caption{Performance of missing-modality settings on RGBNT100.}
\label{tab:missing_modality_rgbnt100}
\renewcommand{\arraystretch}{1.0} 
\resizebox{\linewidth}{!}{
\begin{tabular}{ccccccccccccccc}
\toprule
\multirow{2}{*}{\textbf{Methods}} & \multicolumn{2}{c}{\textbf{M (RGB)}} & \multicolumn{2}{c}{\textbf{M (NIR)}} & \multicolumn{2}{c}{\textbf{M (TIR)}} & \multicolumn{2}{c}{\textbf{M (RGB+NIR)}} & \multicolumn{2}{c}{\textbf{M (RGB+TIR)}} & \multicolumn{2}{c}{\textbf{M (NIR+TIR)}} & \multicolumn{2}{c}{\textbf{Average}} \\
\cmidrule(lr){2-3} \cmidrule(lr){4-5} \cmidrule(lr){6-7} \cmidrule(lr){8-9} \cmidrule(lr){10-11} \cmidrule(lr){12-13} \cmidrule(lr){14-15}
 & \textbf{mAP} & \textbf{R-1} & \textbf{mAP} & \textbf{R-1} & \textbf{mAP} & \textbf{R-1} & \textbf{mAP} & \textbf{R-1} & \textbf{mAP} & \textbf{R-1} & \textbf{mAP} & \textbf{R-1} & \textbf{mAP} & \textbf{R-1} \\
\midrule
TOP-ReID & 70.6 & 90.6 & 77.9 & 94.5 & 64.0 & \underline{81.5} & 42.5 & 69.3 & 45.9 & 65.4 & 55.4 & 77.8 & 59.4 & 79.9 \\
DeMo & \underline{81.0} & \underline{94.5} & \underline{84.1} & \underline{96.5} & \underline{71.1} & \textbf{87.6} & \underline{50.2} & \underline{73.7} & \underline{59.6} & \underline{78.1} & \underline{66.3} & \underline{82.8} & \underline{68.7} & \underline{85.5} \\
\textbf{Ours} & \textbf{83.3} & \textbf{96.2} & \textbf{88.7} & \textbf{98.0} & \textbf{76.0} & \textbf{87.6} & \textbf{63.4} & \textbf{88.7} & \textbf{64.7} & \textbf{79.4} & \textbf{73.7} & \textbf{88.5} & \textbf{75.0} & \textbf{89.7} \\
\bottomrule
\end{tabular}
}
\end{table*}

\noindent\textbf{Evaluation on Missing-Modality Scenarios.}
Beyond standard configurations, we further investigate the robustness of our approach against incomplete multi-modal inputs by evaluating it in missing-modality scenarios. As shown in Table~\ref{tab:missing_modality_rgbnt100}, our method outperforms recent strong baselines such as TOP-ReID and DeMo. Notably, without relying on task-specific reconstruction designs, our model can reduce the influence of unavailable or unreliable modalities through semantic-driven routing. Specifically, our method achieves an average mAP of 75.0\% and Rank-1 of 89.7\%, surpassing DeMo by 6.3\% in mAP. These results provide evidence for the strong robustness of our approach in handling severely incomplete multi-modal inputs. Additional results are provided in the appendix.

\subsection{Ablation Study}
\label{Ablation}

\begin{table}[htbp]
    \centering
    \small 
    \providecommand{\xmark}{\ding{55}} 
    \renewcommand{\arraystretch}{1.1} 
    
    \begin{minipage}[t]{0.54\linewidth}
        \centering
        \caption{Performance comparison and parameters (M) with different modules.}
        \label{tab:ablation_studies}
        \setlength{\tabcolsep}{2.5pt} 
        \begin{tabular}{c c@{\hspace{0.4em}}c@{\hspace{0.4em}}c cc cc}
            \toprule
            \multirow{2}{*}{Models} & \multicolumn{3}{c}{Modules} & \multicolumn{2}{c}{RGBNT201} & \multicolumn{2}{c}{MSVR310} \\
            \cmidrule(lr){2-4} \cmidrule(lr){5-6} \cmidrule(lr){7-8}
             & SAFE & LMDR & FGPA & mAP & R-1 & mAP & R-1 \\
            \midrule
            A(86.41) & \xmark & \xmark & \xmark & 72.1 & 76.2 & 45.4 & 62.4 \\
            B(91.14) & \checkmark & \xmark & \xmark & 74.8 & 77.6 & 53.6 & 65.8 \\
            C(99.55) & \checkmark & \checkmark & \xmark & 77.6 & 79.8 & 57.1 & 68.0 \\
            D(99.55) & \checkmark & \checkmark & \checkmark & \textbf{84.2} & \textbf{87.6} & \textbf{59.5} & \textbf{74.6} \\
            \bottomrule
        \end{tabular}
    \end{minipage}\hfill %
    \begin{minipage}[t]{0.44\linewidth}
        \centering
        \caption{Ablation of different alignment strategies in FGPA.}
        \label{tab:ablation_align_rgbnt201}
        \setlength{\tabcolsep}{3pt}
        \begin{tabular}{l cccc}
            \toprule
            \multirow{2}{*}{Methods} & \multicolumn{4}{c}{RGBNT201} \\ 
            \cmidrule(lr){2-5}
             & mAP & R-1 & R-5 & R-10 \\ 
            \midrule
            Point-wise                                     & 78.6 & 83.1 & 90.6 & 92.2 \\
            Structure-weighted                                  & 79.8 & 83.6 & 89.6 & 93.8 \\
            FGPA ($\mathcal{L}_{vv}$)                  & 80.7 & 85.5 & 91.1 & 92.7 \\ 
            \textbf{FGPA ($\mathcal{L}_{vv}+\mathcal{L}_{tv}$)} & \textbf{84.2} & \textbf{87.6} & \textbf{92.8} & \textbf{94.7} \\
            \bottomrule
        \end{tabular}
    \end{minipage}
\end{table}

\noindent\textbf{Effects of Key Modules.}
An in-depth ablation study, detailed in Table~\ref{tab:ablation_studies}, is conducted to isolate and quantify the specific contribution of each proposed component within LAMP. Baseline Model A uses only standard visual and textual encoders. Incorporating the SAFE module improves the mAP on RGBNT201 from 72.1\% to 74.8\%, validating that early text-image interaction effectively enriches local discriminative cues. Model C further integrates LMDR, which provides a significant performance boost, reaching 57.1\% mAP on MSVR310. This confirms our core motivation that utilizing stable textual priors as control signals successfully mitigates the unreliability of purely visual self-evaluation, preventing the erroneous amplification of noisy modalities. Finally, the full framework achieves 84.2\% mAP and 87.6\% Rank-1 on RGBNT201, demonstrating that macroscopic geometric consistency is important for mitigating cross-modal structural distortion.

\noindent\textbf{Impact of Alignment Strategies.}
To analyze the design of FGPA, we compare different alignment strategies and their effects in Table~\ref{tab:ablation_align_rgbnt201}. The traditional Point-wise alignment yields an mAP of 78.6\%, while the purely structure-weighted approach achieves 79.8\%. These suboptimal results clearly indicate that relying solely on absolute feature distances or pure structural layouts is insufficient to handle complex modality gaps. By coupling feature transport with structural matching via the Fused Gromov-Wasserstein distance, the FGPA ($\mathcal{L}_{vv}$) variant improves the mAP to 80.7\%, effectively harmonizing the identity-level relational geometry across visual modalities. Ultimately, the integration of the text-to-visual semantic anchoring FGPA ($\mathcal{L}_{vv}+\mathcal{L}_{tv}$) attains the highest mAP of 84.2\% and Rank-1 of 87.6\%. This confirms that textual prototypes provide stable global references and inherently help prevent severe cross-modal geometric drift.

\begin{table}[htbp]
    \centering
    \small               %
    \renewcommand{\arraystretch}{1.1}  %
    \setlength{\tabcolsep}{4pt}        %
    \begin{minipage}[t]{0.42\linewidth}
        \centering
        \caption{Impact of the textual modality.}
        \label{tab:text_rgbnt201}
        \setlength{\tabcolsep}{1.7pt}
        \begin{tabular}{c cccc}
            \toprule
            \multirow{2}{*}{Models} & \multicolumn{4}{c}{RGBNT201} \\
            \cmidrule(lr){2-5}
            & mAP & R-1 & R-5 & R-10 \\
            \midrule
            LAMP (w/o Text)   & 78.5 & 82.1 & 90.2 & 92.7 \\
            LAMP (Test w/o Text)   & 83.5 & 86.8 & 92.3 & 94.6 \\
            \textbf{LAMP (Full)}   & \textbf{84.2} & \textbf{87.6} & \textbf{92.8} & \textbf{94.7} \\
            \bottomrule
        \end{tabular}
    \end{minipage}\hfill
    \begin{minipage}[t]{0.55\linewidth}
        \centering
        \caption{Effects of Different Fusion Strategies.}
        \label{tab:weight_rgbnt201}
        \begin{tabular}{c cccc}
            \toprule
            \multirow{2}{*}{Methods} & \multicolumn{4}{c}{RGBNT201} \\ 
            \cmidrule(lr){2-5}
             & mAP & R-1 & R-5 & R-10 \\ 
            \midrule
            Unweighted Fusion               & 78.1 & 81.7 & 89.8 & 92.6 \\ 
            Visual Dynamic Fusion                  & 80.3 & 85.3 & 91.9 & \textbf{94.7} \\ 
            \textbf{LAMP (Ours)} & \textbf{84.2} & \textbf{87.6} & \textbf{92.8} & \textbf{94.7} \\
            \bottomrule
        \end{tabular}
    \end{minipage}
\end{table}

\noindent\textbf{Impact of the Textual Modality.}
To investigate the framework's dependence on language inputs, we conduct ablation experiments on the textual modality, with results detailed in Table~\ref{tab:text_rgbnt201}. Removing the text modality entirely during both training and inference yields an mAP of 78.5\% and a Rank-1 accuracy of 82.1\%. In contrast, when the model is trained with text but evaluated without textual features during inference, it achieves a highly competitive mAP of 83.5\% and Rank-1 of 86.8\%. Although this performance is slightly lower than the full LAMP model, the substantial 5.0\% mAP improvement over the pure visual baseline is significant. This demonstrates that the visual encoders and dynamic routing module successfully internalize text-guided semantic priors during the training phase. Consequently, the network inherently approximates the semantic-driven fusion strategy, ensuring robust multi-modal retrieval even when textual descriptions are unavailable at deployment.

\noindent\textbf{Effects of Different Fusion Strategies.}
The effectiveness of semantic-guided integration is evaluated by comparing different multi-modal fusion mechanisms in Table~\ref{tab:weight_rgbnt201}. The traditional Unweighted Fusion yields a baseline mAP of 78.1\%, as it treats all modalities equally and fails to adapt to dynamic environmental degradation. Upgrading to a purely Visual-Driven Dynamic Fusion, which uses sample-level weighting based on visual self-attention~\cite{wang2025demo}, improves the mAP to 80.3\%. However, as discussed in our motivation, relying solely on visual features to evaluate their own reliability is brittle, especially when the visual evidence itself is severely corrupted. In contrast, our proposed Language-Modulated Dynamic Routing (LMDR) explicitly utilizes textual descriptions as stable semantic priors to guide the weight distribution. By effectively bypassing the limitations of visual self-evaluation, our text-guided approach achieves the optimal performance of 84.2\% mAP and 87.6\% Rank-1. This progression demonstrates the superiority of semantic-driven fusion \mbox{in complex dynamic scenes}.

\subsection{Visualization Analysis}
\label{Visualization}
\begin{figure*}[ht]
\centering  
\includegraphics[width=1.0\linewidth]{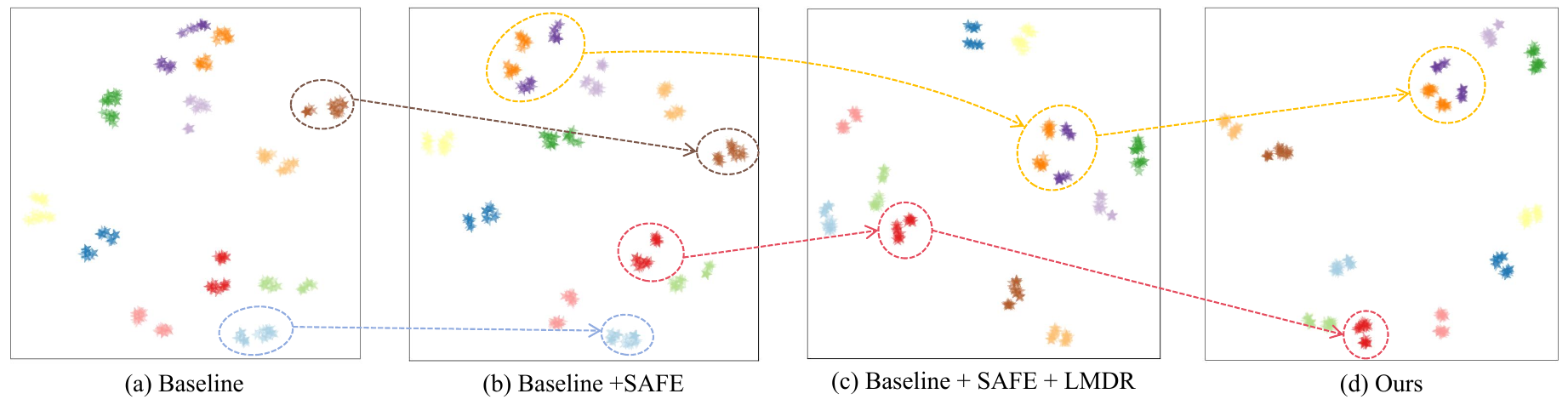}
    \caption{Feature distributions with t-SNE on the RGBNT201 dataset.}
    \label{fig:tsne_evolution}
\vspace{-6pt}
\end{figure*}

\noindent\textbf{Multi-modal Feature Distributions.}
The evolution of the feature space across successive modules is visually captured through the t-SNE~\cite{van2008visualizing} distributions depicted in Figure~\ref{fig:tsne_evolution}. 
The Baseline (Figure~\ref{fig:tsne_evolution}(a)) forms basic clusters but retains a noticeable modality gap.
Introducing SAFE (Figure~\ref{fig:tsne_evolution}(b)) and LMDR (Figure~\ref{fig:tsne_evolution}(c)) progressively bridges this gap and reduces outliers by utilizing fine-grained interaction and high-level language control signals.
Finally, the Full Framework (Figure~\ref{fig:tsne_evolution}(d)) achieves the most distinct intra-class compactness, confirming that the structure-preserving alignment effectively unifies the heterogeneous metric spaces for retrieval.

\begin{figure}[htbp]
    \centering
    \begin{minipage}[t]{0.38\linewidth}
        \centering
        \includegraphics[width=\linewidth]{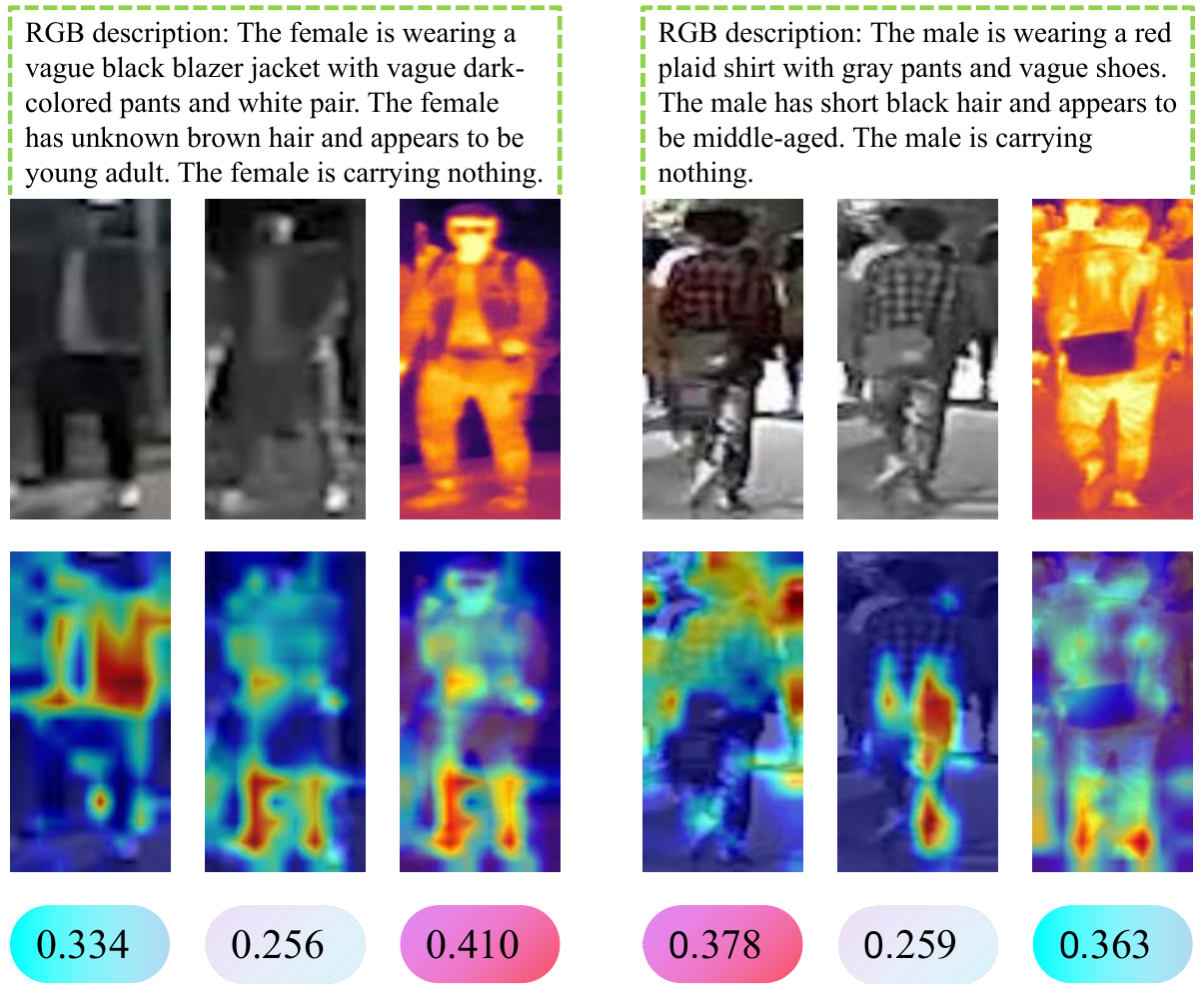}
        \caption{Visualization results and modality weights distribution.}
        \label{fig:weights}
    \end{minipage}
    \hfill %
    \begin{minipage}[t]{0.58\linewidth}
        \centering
        \includegraphics[width=\linewidth]{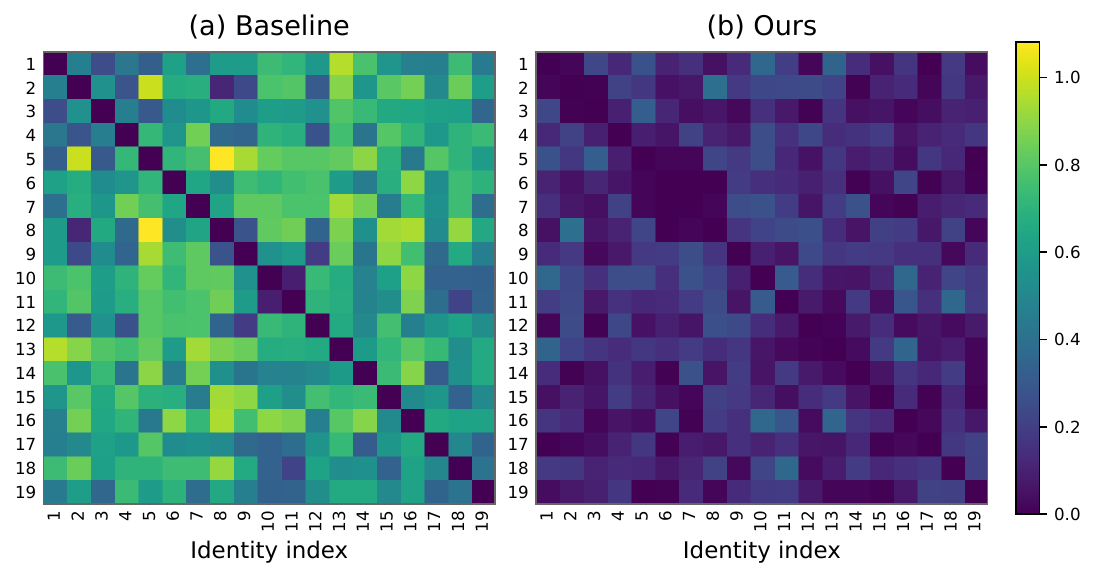}
        \caption{Comparison of structural discrepancy matrices between RGB and TIR modalities on the training set.}%
        \label{fig:heatmap}
    \end{minipage}
\par\vspace{-6pt}
\end{figure}

\noindent\textbf{Visualization of Dynamic Modality Weights.}
Figure~\ref{fig:weights} visualizes adaptive modality weights under different environments to illustrate the routing behavior of LMDR. Across different scenarios, LMDR tends to assign higher weights to modalities with clearer visual evidence. This dynamic adjustment suggests that language signals help the model perceive environmental changes, providing better interpretability than static fusion strategies.

\noindent\textbf{Visualization of Geometric Consistency.}
To analyze whether FGPA better preserves cross-modal geometry, we visualize the structural discrepancy between RGB and infrared prototypes in Figure~\ref{fig:heatmap}. Compared with the baseline, our FGPA-equipped model yields consistently lower discrepancies, indicating better preservation of cross-modal geometric structure and demonstrating that FGPA facilitates a more coherent alignment of identity-level relationships across heterogeneous modalities.

\vspace{-6pt}
\section{Conclusion}
\label{Conclusion}
In this paper, we present LAMP, a unified framework addressing dynamic environmental variations and geometric misalignment in multi-modal object ReID.
Leveraging language as a high-level control signal, our Language-Modulated Dynamic Routing (LMDR) adaptively recalibrates representations to effectively suppress environmental interference.
Concurrently, the Fused Geometric Prototype Alignment (FGPA) enforces structural consistency via the Fused Gromov-Wasserstein distance, preserving fine-grained discriminative cues while enhancing the geometric structure consistency of cross-modal features.
Extensive experiments on three heterogeneous benchmarks validate the effectiveness of our strategy, demonstrating superior performance against existing competitive methods.

\vspace{-6pt}
\begin{ack}
This work was supported by the Sichuan Science and Technology Planning Project under Grants 2026YFRG0036, 2026ZDZX0010, and 2024ZDZX0004, the National Natural Science Foundation of China under Grant 62372315, the China Postdoctoral Science Foundation under Grant 2026T190425, the Innovation Research Foundation of National University of Defense Technology under Grant 26-ZZCX-JDZ-54, and the Chengdu Science and Technology Project \mbox{under Grant 2023-XT00-00004-GX}.
\end{ack}

\bibliographystyle{plain}  %
\bibliography{references}  %

\begin{thebibliography}{10}

\bibitem{ba2016layer}
Jimmy~Lei Ba, Jamie~Ryan Kiros, and Geoffrey~E Hinton.
\newblock Layer normalization.
\newblock {\em arXiv preprint arXiv:1607.06450}, 2016.

\bibitem{Chen2026}
Jiali Chen, Ruitao Pu, Dezhong Peng, Xiaomin Song, Yingke Chen, and Yuan Sun.
\newblock External guidance incomplete cross-modal hashing.
\newblock {\em IEEE Transactions on Image Processing}, 35:2596--2608, 2026.

\bibitem{chen2020graph}
Liqun Chen, Zhe Gan, Yu~Cheng, Linjie Li, Lawrence Carin, and Jingjing Liu.
\newblock Graph optimal transport for cross-domain alignment.
\newblock In {\em International Conference on Machine Learning}, pages 1542--1553. PMLR, 2020.

\bibitem{courty2017jdot}
Nicolas Courty, R{\'e}mi Flamary, Amaury Habrard, and Alain Rakotomamonjy.
\newblock Joint distribution optimal transportation for domain adaptation.
\newblock {\em Advances in Neural Information Processing Systems}, 30, 2017.

\bibitem{Unicat_arxiv_2023}
Jennifer Crawford, Haoli Yin, Luke McDermott, and Daniel Cummings.
\newblock Unicat: Crafting a stronger fusion baseline for multimodal re-identification.
\newblock In {\em UniReps: the First Workshop on Unifying Representations in Neural Models}, 2023.

\bibitem{cuturi2013sinkhorn}
Marco Cuturi.
\newblock Sinkhorn distances: Lightspeed computation of optimal transport.
\newblock {\em Advances in Neural Information Processing Systems}, 26, 2013.

\bibitem{deng2025decoupled}
Yifei Deng, Chenglong Li, Zhengyu Chen, Ziheng Xu, and Jin Tang.
\newblock Decoupled cross-modal alignment network for text-{RGBT} person retrieval and a high-quality benchmark.
\newblock {\em Information Fusion}, 127:103948, 2026.

\bibitem{dong2025desanet}
Wenjiao Dong, Xi~Yang, De~Cheng, Nannan Wang, and Xinbo Gao.
\newblock Escaping modal interactions: An efficient desanet for multi-modal object re-identification.
\newblock {\em IEEE Transactions on Image Processing}, 34:5068--5083, 2025.

\bibitem{fengmultimodal}
Yanglin Feng, Yang Qin, Dezhong Peng, Rui Wang, Xiaomin Song, and Peng Hu.
\newblock Multimodal nested learning for decoupled and coordinated optimization.
\newblock In {\em Proceedings of the 43rd International Conference on Machine Learning}, volume 306, pages 30321--30341, 2026.

\bibitem{feng2025mdreid}
Yingying Feng, Jie Li, Jie Hu, Yukang Zhang, Lei Tan, and Jiayi Ji.
\newblock {MDReID}: Modality-decoupled learning for any-to-any multi-modal object re-identification.
\newblock In {\em Advances in Neural Information Processing Systems}, 2025.

\bibitem{feng2025mfrnet}
Yingying Feng, Jie Li, Chi Xie, Lei Tan, and Jiayi Ji.
\newblock Multi-modal object re-identification via sparse mixture-of-experts.
\newblock In {\em Forty-second International Conference on Machine Learning}, volume 267 of {\em Proceedings of Machine Learning Research}, pages 16796--16807. PMLR, 2025.

\bibitem{GAFNet_ICSP_2022}
Jinbo Guo, Xiaojing Zhang, Zhengyi Liu, and Yuan Wang.
\newblock Generative and attentive fusion for multi-spectral vehicle re-identification.
\newblock In {\em 2022 7th International Conference on Intelligent Computing and Signal Processing (ICSP)}, pages 1565--1572. IEEE, 2022.

\bibitem{he2020momentum}
Kaiming He, Haoqi Fan, Yuxin Wu, Saining Xie, and Ross Girshick.
\newblock Momentum contrast for unsupervised visual representation learning.
\newblock In {\em Proceedings of the IEEE/CVF Conference on Computer Vision and Pattern Recognition}, pages 9729--9738, 2020.

\bibitem{he2021transreid}
Shuting He, Hao Luo, Pichao Wang, Fan Wang, Hao Li, and Wei Jiang.
\newblock {TransReID}: Transformer-based object re-identification.
\newblock In {\em Proceedings of the IEEE/CVF International Conference on Computer Vision}, pages 15013--15022, 2021.

\bibitem{hermans2017defense}
Alexander Hermans, Lucas Beyer, and Bastian Leibe.
\newblock In defense of the triplet loss for person re-identification.
\newblock {\em arXiv preprint arXiv:1703.07737}, 2017.

\bibitem{koutnnls}
Zhiqiang Kou, Jing Wang, Yuheng Jia, Biao Liu, and Xin Geng.
\newblock Instance-dependent inaccurate label distribution learning.
\newblock {\em IEEE Transactions on Neural Networks and Learning Systems}, 36:1425--1437, 2025.

\bibitem{li2024unsupervised}
Bin Li, Ye~Shi, Qian Yu, and Jingya Wang.
\newblock Unsupervised cross-domain image retrieval via prototypical optimal transport.
\newblock In {\em Proceedings of the AAAI Conference on Artificial Intelligence}, volume~38, pages 3009--3017, 2024.

\bibitem{li2024day}
Hongchao Li, Jingong Chen, Aihua Zheng, Yong Wu, and Yonglong Luo.
\newblock Day-night cross-domain vehicle re-identification.
\newblock In {\em Proceedings of the IEEE/CVF Conference on Computer Vision and Pattern Recognition}, pages 12626--12635, 2024.

\bibitem{li2020msvrc}
Hongchao Li, Chenglong Li, Xianpeng Zhu, Aihua Zheng, and Bin Luo.
\newblock Multi-spectral vehicle re-identification: A challenge.
\newblock In {\em Proceedings of the AAAI Conference on Artificial Intelligence}, pages 11345--11353, 2020.

\bibitem{li2025next}
Shihao Li, Chenglong Li, Aihua Zheng, Andong Lu, Jin Tang, and Jixin Ma.
\newblock {NEXT}: Multi-grained mixture of experts via text-modulation for multi-modal object re-id.
\newblock {\em arXiv preprint arXiv:2505.20001}, 2025.

\bibitem{li2025icpl}
Shihao Li, Chenglong Li, Aihua Zheng, Jin Tang, and Bin Luo.
\newblock {ICPL-ReID}: Identity-conditional prompt learning for multi-spectral object re-identification.
\newblock {\em IEEE Transactions on Multimedia}, 28:599--613, 2026.

\bibitem{li2023clipreid}
Siyuan Li, Li~Sun, and Qingli Li.
\newblock {CLIP-ReID}: exploiting vision-language model for image re-identification without concrete text labels.
\newblock In {\em Proceedings of the AAAI Conference on Artificial Intelligence}, volume~37, pages 1405--1413, 2023.

\bibitem{li2025robust}
Yongxiang Li, Yuan Sun, Yang Qin, Dezhong Peng, Xi~Peng, and Peng Hu.
\newblock Robust duality learning for unsupervised visible-infrared person re-identification.
\newblock {\em IEEE Transactions on Information Forensics and Security}, 20:1937--1948, 2025.

\bibitem{liu2021watching}
Xuehu Liu, Pingping Zhang, Chenyang Yu, Huchuan Lu, and Xiaoyun Yang.
\newblock Watching you: Global-guided reciprocal learning for video-based person re-identification.
\newblock In {\em Proceedings of the IEEE/CVF Conference on Computer Vision and Pattern Recognition}, pages 13334--13343, 2021.

\bibitem{liu2026signal}
Yangyang Liu, Yuhao Wang, and Pingping Zhang.
\newblock Signal: Selective interaction and global-local alignment for multi-modal object re-identification.
\newblock In {\em Proceedings of the AAAI Conference on Artificial Intelligence}, volume~40, pages 7359--7367, 2026.

\bibitem{memoli2011gw}
Facundo M{\'e}moli.
\newblock {Gromov--Wasserstein} distances and the metric approach to object matching.
\newblock {\em Foundations of Computational Mathematics}, 11(4):417--487, 2011.

\bibitem{oord2018representation}
Aaron van~den Oord, Yazhe Li, and Oriol Vinyals.
\newblock Representation learning with contrastive predictive coding.
\newblock {\em arXiv preprint arXiv:1807.03748}, 2018.

\bibitem{park2021learning}
Hyunjong Park, Sanghoon Lee, Junghyup Lee, and Bumsub Ham.
\newblock Learning by aligning: Visible-infrared person re-identification using cross-modal correspondences.
\newblock In {\em Proceedings of the IEEE/CVF International Conference on Computer Vision}, pages 12046--12055, 2021.

\bibitem{peyre2019computational}
Gabriel Peyr{\'e} and Marco Cuturi.
\newblock Computational optimal transport: With applications to data science.
\newblock {\em Foundations and Trends{\textregistered} in Machine Learning}, 11(5-6):355--607, 2019.

\bibitem{Pu2026NOTO}
Ruitao Pu, Chao Su, Peng Hu, Zhenwen Ren, Dezhong Peng, and Yuan Sun.
\newblock {NOTO}: Noise-tolerate evidential learning for open-set cross-modal retrieval.
\newblock {\em IEEE Transactions on Image Processing}, 35:6237--6247, 2026.

\bibitem{qian2017multi}
Xuelin Qian, Yanwei Fu, Yu-Gang Jiang, Tao Xiang, and Xiangyang Xue.
\newblock Multi-scale deep learning architectures for person re-identification.
\newblock In {\em Proceedings of the IEEE International Conference on Computer Vision}, pages 5399--5408, 2017.

\bibitem{radford2021clip}
Alec Radford, Jong~Wook Kim, Chris Hallacy, Aditya Ramesh, Gabriel Goh, Sandhini Agarwal, Girish Sastry, Amanda Askell, Pamela Mishkin, Jack Clark, et~al.
\newblock Learning transferable visual models from natural language supervision.
\newblock In {\em International Conference on Machine Learning}, pages 8748--8763. PMLR, 2021.

\bibitem{rao2021counterfactual}
Yongming Rao, Guangyi Chen, Jiwen Lu, and Jie Zhou.
\newblock Counterfactual attention learning for fine-grained visual categorization and re-identification.
\newblock In {\em Proceedings of the IEEE/CVF International Conference on Computer Vision}, pages 1025--1034, 2021.

\bibitem{su2026ccl}
Chao Su, Shuying Li, Ruitao Pu, Dezhong Peng, Zhenwen Ren, and Yuan Sun.
\newblock Correspondence cognitive learning for multi-modal object re-identification.
\newblock In {\em Proceedings of the 43rd International Conference on Machine Learning}, volume 306 of {\em Proceedings of Machine Learning Research}, pages 116082--116098, 2026.

\bibitem{su2026atch}
Chao Su, Yanan Li, Xu~Wang, Yingke Chen, Huiming Zheng, Dezhong Peng, and Yuan Sun.
\newblock Ambiguity-tolerant cross-modal hashing with partial labels.
\newblock In {\em Proceedings of the AAAI Conference on Artificial Intelligence}, volume~40, pages 25636--25644, 2026.

\bibitem{su2026nacd}
Chao Su, Likang Peng, Yuan Sun, Dezhong Peng, Xi~Peng, and Xu~Wang.
\newblock Neighbor-aware contrastive disambiguation for cross-modal hashing with redundant annotations.
\newblock In {\em Advances in Neural Information Processing Systems}, volume~38, pages 108581--108603, 2025.

\bibitem{su2025dica}
Chao Su, Huiming Zheng, Dezhong Peng, and Xu~Wang.
\newblock {DiCA}: Disambiguated contrastive alignment for cross-modal retrieval with partial labels.
\newblock In {\em Proceedings of the AAAI Conference on Artificial Intelligence}, volume~39, pages 20610--20618, 2025.

\bibitem{sun2018beyond}
Yifan Sun, Liang Zheng, Yi~Yang, Qi~Tian, and Shengjin Wang.
\newblock Beyond part models: Person retrieval with refined part pooling (and a strong convolutional baseline).
\newblock In {\em Proceedings of the European Conference on Computer Vision (ECCV)}, pages 480--496, 2018.

\bibitem{szegedy2016rethinking}
Christian Szegedy, Vincent Vanhoucke, Sergey Ioffe, Jon Shlens, and Zbigniew Wojna.
\newblock Rethinking the inception architecture for computer vision.
\newblock In {\em Proceedings of the IEEE Conference on Computer Vision and Pattern Recognition}, pages 2818--2826, 2016.

\bibitem{tan2024harnessing}
Wentan Tan, Changxing Ding, Jiayu Jiang, Fei Wang, Yibing Zhan, and Dapeng Tao.
\newblock Harnessing the power of {MLLMs} for transferable text-to-image person reid.
\newblock In {\em Proceedings of the IEEE/CVF Conference on Computer Vision and Pattern Recognition}, pages 17127--17137, 2024.

\bibitem{van2008visualizing}
Laurens van~der Maaten and Geoffrey Hinton.
\newblock Visualizing data using {t-SNE}.
\newblock {\em Journal of Machine Learning Research}, 9(86):2579--2605, 2008.

\bibitem{vayer2020fused}
Titouan Vayer, Laetitia Chapel, R{\'e}mi Flamary, Romain Tavenard, and Nicolas Courty.
\newblock Fused {Gromov-Wasserstein} distance for structured objects.
\newblock {\em Algorithms}, 13(9):212, 2020.

\bibitem{villani2008optimal}
C{\'e}dric Villani.
\newblock {\em Optimal transport: old and new}, volume 338.
\newblock Springer, 2008.

\bibitem{wan2025ugg}
Xixi Wan, Aihua Zheng, Bo~Jiang, Beibei Wang, Chenglong Li, and Jin Tang.
\newblock {UGG-ReID}: Uncertainty-guided graph model for multi-modal object re-identification.
\newblock {\em arXiv preprint arXiv:2507.04638}, 2025.

\bibitem{wang2025mambapro}
Yuhao Wang, Xuehu Liu, Tianyu Yan, Yang Liu, Aihua Zheng, Pingping Zhang, and Huchuan Lu.
\newblock {MambaPro}: Multi-modal object re-identification with mamba aggregation and synergistic prompt.
\newblock In {\em Proceedings of the AAAI Conference on Artificial Intelligence}, volume~39, pages 8150--8158, 2025.

\bibitem{wang2024topreid}
Yuhao Wang, Xuehu Liu, Pingping Zhang, Hu~Lu, Zhengzheng Tu, and Huchuan Lu.
\newblock {TOP-ReID}: Multi-spectral object re-identification with token permutation.
\newblock In {\em Proceedings of the AAAI Conference on Artificial Intelligence}, volume~38, pages 5758--5766, 2024.

\bibitem{wang2025demo}
Yuhao Wang, Yang Liu, Aihua Zheng, and Pingping Zhang.
\newblock {DeMo}: Decoupled feature-based mixture of experts for multi-modal object re-identification.
\newblock In {\em Proceedings of the AAAI Conference on Artificial Intelligence}, volume~39, pages 8141--8149, 2025.

\bibitem{wang2025idea}
Yuhao Wang, Yongfeng Lv, Pingping Zhang, and Huchuan Lu.
\newblock {IDEA}: Inverted text with cooperative deformable aggregation for multi-modal object re-identification.
\newblock In {\em Proceedings of the IEEE/CVF Conference on Computer Vision and Pattern Recognition}, pages 29701--29710, 2025.

\bibitem{HTT_AAAI_2024}
Zi~Wang, Huaibo Huang, Aihua Zheng, and Ran He.
\newblock Heterogeneous test-time training for multi-modal person re-identification.
\newblock In {\em Proceedings of the AAAI Conference on Artificial Intelligence}, volume~38, pages 5850--5858, 2024.

\bibitem{wang2022ieee}
Zi~Wang, Chenglong Li, Aihua Zheng, Ran He, and Jin Tang.
\newblock Interact, embed, and enlarge: Boosting modality-specific representations for multi-modal person re-identification.
\newblock In {\em Proceedings of the AAAI Conference on Artificial Intelligence}, volume~36, pages 2633--2641, 2022.

\bibitem{Yang2025}
Xi~Yang, Wenjiao Dong, De~Cheng, Nannan Wang, and Xinbo Gao.
\newblock {TIENet}: A tri-interaction enhancement network for multimodal person reidentification.
\newblock {\em IEEE Transactions on Neural Networks and Learning Systems}, 36(6):9852--9863, June 2025.

\bibitem{yang2024pedestrian}
Zexian Yang, Dayan Wu, Chenming Wu, Zheng Lin, Jingzi Gu, and Weiping Wang.
\newblock A pedestrian is worth one prompt: Towards language guidance person re-identification.
\newblock In {\em Proceedings of the IEEE/CVF Conference on Computer Vision and Pattern Recognition}, pages 17343--17353, 2024.

\bibitem{ye2022survey}
Mang Ye, Jianbing Shen, Gaojie Lin, Tao Xiang, Ling Shao, and Steven C.~H. Hoi.
\newblock Deep learning for person re-identification: A survey and outlook.
\newblock {\em IEEE Transactions on Pattern Analysis and Machine Intelligence}, 44(6):2872--2893, 2022.

\bibitem{RSCNet_TCSVT_2024}
Zhi Yu, Zhiyong Huang, Mingyang Hou, Jiaming Pei, Yan Yan, Yushi Liu, and Daming Sun.
\newblock Representation selective coupling via token sparsification for multi-spectral object re-identification.
\newblock {\em IEEE Transactions on Circuits and Systems for Video Technology}, 35(4):3633--3648, April 2025.

\bibitem{zhang2021hat}
Guowen Zhang, Pingping Zhang, Jinqing Qi, and Huchuan Lu.
\newblock {HAT}: Hierarchical aggregation transformers for person re-identification.
\newblock In {\em Proceedings of the 29th ACM International Conference on Multimedia}, pages 516--525, 2021.

\bibitem{zhang2024magic}
Pingping Zhang, Yuhao Wang, Yang Liu, Zhengzheng Tu, and Huchuan Lu.
\newblock Magic tokens: Select diverse tokens for multi-modal object re-identification.
\newblock In {\em Proceedings of the IEEE/CVF Conference on Computer Vision and Pattern Recognition}, pages 17117--17126, 2024.

\bibitem{zhang2025prompt}
Shizhou Zhang, Wenlong Luo, De~Cheng, Yinghui Xing, Guoqiang Liang, Peng Wang, and Yanning Zhang.
\newblock Prompt-based modality alignment for effective multi-modal object re-identification.
\newblock {\em IEEE Transactions on Image Processing}, 34:2450--2462, 2025.

\bibitem{DENet_arxiv_2023}
Aihua Zheng, Ziling He, Zi~Wang, Chenglong Li, and Jin Tang.
\newblock Dynamic enhancement network for partial multi-modality person re-identification.
\newblock {\em arXiv preprint arXiv:2305.15762}, 2023.

\bibitem{zheng2021pfnet}
Aihua Zheng, Zi~Wang, Zihan Chen, Chenglong Li, and Jin Tang.
\newblock Robust multi-modality person re-identification.
\newblock In {\em Proceedings of the AAAI Conference on Artificial Intelligence}, volume~35, pages 3529--3537, 2021.

\bibitem{zheng2023ccnet}
Aihua Zheng, Xianpeng Zhu, Zhiqi Ma, Chenglong Li, Jin Tang, and Jixin Ma.
\newblock Cross-directional consistency network with adaptive layer normalization for multi-spectral vehicle re-identification and a high-quality benchmark.
\newblock {\em Information Fusion}, 100:101901, 2023.

\bibitem{zhong2020random}
Zhun Zhong, Liang Zheng, Guoliang Kang, Shaozi Li, and Yi~Yang.
\newblock Random erasing data augmentation.
\newblock In {\em Proceedings of the AAAI Conference on Artificial Intelligence}, volume~34, pages 13001--13008, 2020.

\end{thebibliography}
\newpage
\appendix

\section{Supplementary Material}

This supplementary material provides additional details and analyses to support the main paper. 
We first present a stability analysis of the proposed FGPA objective under bounded prototype perturbations. 
We then report additional ablation studies and hyperparameter analyses to further validate the effectiveness of each component. 
Finally, we provide more qualitative results to illustrate the behavior of LAMP under diverse multi-modal scenarios.
\subsection{Stability of FGPA under Prototype Perturbations}
\label{sec:fgpa_theory}

We analyze the sensitivity of the FGW-based alignment objective under bounded perturbations of one modality. For clarity, we consider a pair of modalities; the tri-modal objective in the main paper is obtained by summing over modality pairs. Let $K$ denote the number of active identity classes in the current mini-batch. We assume that all prototypes are $L_2$-normalized and each class carries uniform mass $1/K$. The feasible coupling set is
\begin{equation}
\label{eq:fgpa_theory_u}
\mathcal U=
\Big\{
\mathbf T\in \mathbb R_+^{K\times K}
\mid
\mathbf T\mathbf 1=\frac{1}{K}\mathbf 1,\;
\mathbf T^\top\mathbf 1=\frac{1}{K}\mathbf 1
\Big\},
\end{equation}
where $\mathbf 1$ denotes the $K$-dimensional all-one vector.

Suppose the prototype set of one modality changes from $\mathbf Y=\{\mathbf y_j\}_{j=1}^K$ to $\tilde{\mathbf Y}=\{\tilde{\mathbf y}_j\}_{j=1}^K$, with
\begin{equation}
\label{eq:fgpa_theory_perturb}
\max_j \|\tilde{\mathbf y}_j-\mathbf y_j\|_2 \le \delta,
\qquad
\|\mathbf x_i\|_2=\|\mathbf y_j\|_2=\|\tilde{\mathbf y}_j\|_2=1.
\end{equation}
The entropic FGW objective for a fixed coupling $\mathbf T$ is
\begin{equation}
\label{eq:fgpa_theory_obj}
\mathcal J_\gamma(\mathbf T;\mathbf X,\mathbf Y)
=
(1-\gamma)\langle \mathbf T,\mathbf A\rangle
+
\gamma \mathcal S(\mathbf T;\mathbf X,\mathbf Y)
-
\varepsilon \mathcal H(\mathbf T),
\end{equation}
where $\mathbf A_{ij}=\|\mathbf x_i-\mathbf y_j\|_2^2$ and
\begin{equation}
\label{eq:fgpa_theory_struct}
\mathcal S(\mathbf T;\mathbf X,\mathbf Y)
=
\sum_{i,k,j,l=1}^{K}
\left(
\mathbf D^{\mathbf X}_{ik}
-
\mathbf D^{\mathbf Y}_{jl}
\right)^2
\mathbf T_{ij}\mathbf T_{kl}.
\end{equation}
The corresponding optimal value is
\begin{equation}
\label{eq:fgpa_theory_val}
d_{\mathrm{FGW}}^\varepsilon(\mathbf X,\mathbf Y)
=
\min_{\mathbf T\in\mathcal U}
\mathcal J_\gamma(\mathbf T;\mathbf X,\mathbf Y).
\end{equation}

\begin{theorem}[Stability of FGPA under bounded prototype perturbations]
\label{thm:fgpa_stability}
There exists a constant $C_\gamma>0$ depending only on $\gamma$ such that
\begin{equation}
\label{eq:fgpa_stability_bound}
\big|
d_{\mathrm{FGW}}^\varepsilon(\mathbf X,\mathbf Y)
-
d_{\mathrm{FGW}}^\varepsilon(\mathbf X,\tilde{\mathbf Y})
\big|
\le
C_\gamma\,\delta + \mathcal O(\delta^2).
\end{equation}
Thus, under bounded prototype perturbations, the entropic FGW objective changes at most linearly up to first order.
\end{theorem}

\begin{proof}
We compare the objectives induced by $\mathbf Y$ and $\tilde{\mathbf Y}$. For the feature cost, the unit-norm assumption gives
\begin{equation}
\label{eq:feature_bound_short}
|\tilde{\mathbf A}_{ij}-\mathbf A_{ij}|
=
\big|
\|\mathbf x_i-\tilde{\mathbf y}_j\|_2^2
-
\|\mathbf x_i-\mathbf y_j\|_2^2
\big|
\le
4\delta+\delta^2.
\end{equation}
Since any feasible $\mathbf T$ is nonnegative and has total mass one, we have
\begin{equation}
\label{eq:feature_inner_bound_short}
\big|\langle \mathbf T,\tilde{\mathbf A}-\mathbf A\rangle\big|
\le
4\delta+\delta^2.
\end{equation}

For the structural term, the perturbation of the intra-modality distance matrix satisfies
\begin{equation}
\label{eq:struct_entry_bound_short}
|\tilde{\mathbf D}^{\mathbf Y}_{jl}-\mathbf D^{\mathbf Y}_{jl}|
\le
\eta,
\qquad
\eta := 8\delta+4\delta^2.
\end{equation}
Because all prototypes are normalized, all pairwise squared distances lie in $[0,4]$. Therefore,
\begin{equation}
\label{eq:struct_square_bound_short}
\left|
\left(
\mathbf D^{\mathbf X}_{ik}
-
\tilde{\mathbf D}^{\mathbf Y}_{jl}
\right)^2
-
\left(
\mathbf D^{\mathbf X}_{ik}
-
\mathbf D^{\mathbf Y}_{jl}
\right)^2
\right|
\le
8\eta+\eta^2.
\end{equation}
Moreover, $\sum_{i,k,j,l}\mathbf T_{ij}\mathbf T_{kl}=(\sum_{i,j}\mathbf T_{ij})^2=1$. Hence,
\begin{equation}
\label{eq:struct_bound_short}
\sup_{\mathbf T\in\mathcal U}
\big|
\mathcal S(\mathbf T;\mathbf X,\tilde{\mathbf Y})
-
\mathcal S(\mathbf T;\mathbf X,\mathbf Y)
\big|
\le
8\eta+\eta^2.
\end{equation}

The entropy term is independent of the prototype coordinates and cancels for a fixed coupling $\mathbf T$. Combining the above bounds, for any $\mathbf T\in\mathcal U$,
\begin{equation}
\label{eq:objective_bound_short}
\big|
\mathcal J_\gamma(\mathbf T;\mathbf X,\tilde{\mathbf Y})
-
\mathcal J_\gamma(\mathbf T;\mathbf X,\mathbf Y)
\big|
\le
(1-\gamma)(4\delta+\delta^2)
+
\gamma(8\eta+\eta^2).
\end{equation}
Finally, using
\[
\left|
\min_{\mathbf T\in\mathcal U} f(\mathbf T)
-
\min_{\mathbf T\in\mathcal U} g(\mathbf T)
\right|
\le
\sup_{\mathbf T\in\mathcal U}|f(\mathbf T)-g(\mathbf T)|,
\]
we obtain
\begin{equation}
\label{eq:final_bound_short}
\big|
d_{\mathrm{FGW}}^\varepsilon(\mathbf X,\mathbf Y)
-
d_{\mathrm{FGW}}^\varepsilon(\mathbf X,\tilde{\mathbf Y})
\big|
\le
C_\gamma\,\delta + \mathcal O(\delta^2),
\end{equation}
where $C_\gamma$ absorbs the first-order constants. This completes the proof.
\end{proof}

\paragraph{Remark.}
This result shows that bounded prototype perturbations induce bounded changes in the FGW-based alignment objective, providing a theoretical explanation for the stability of FGPA under moderate modality variations.

\subsection{Additional Ablations and Hyperparameter Analysis}
\begin{figure}[htbp]
    \centering
    \begin{subfigure}[t]{0.49\linewidth}
        \centering
        \includegraphics[width=\linewidth]{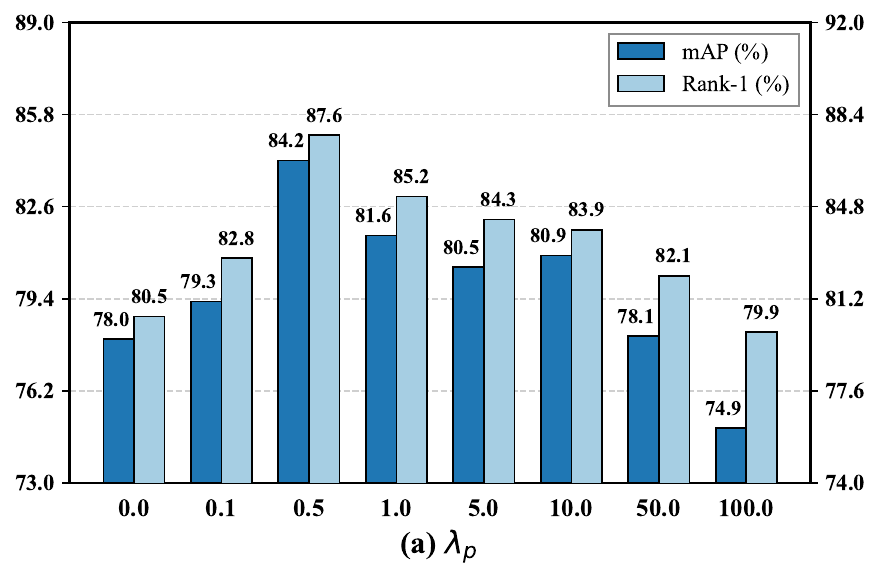}
        \label{fig:lambda_p}
    \end{subfigure}
    \hfill
    \begin{subfigure}[t]{0.49\linewidth}
        \centering
        \includegraphics[width=\linewidth]{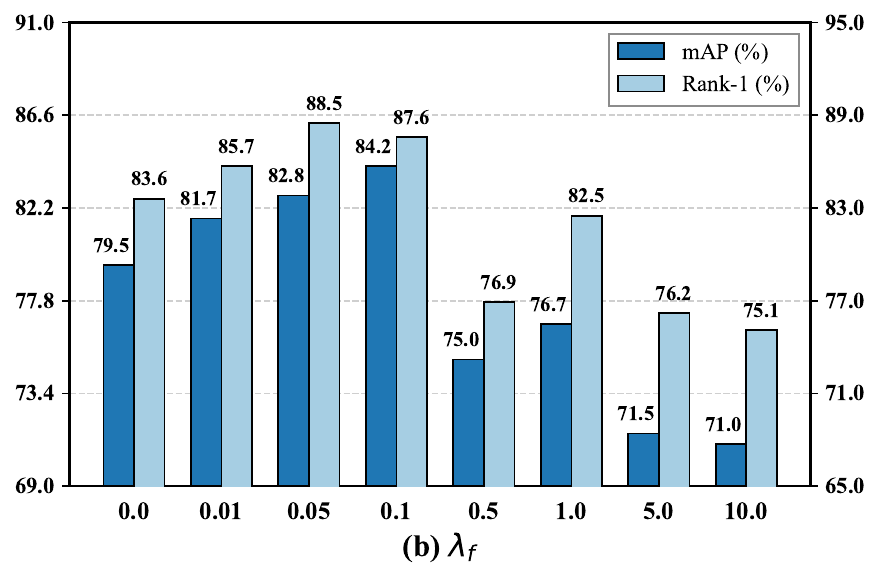}
        \label{fig:lambda_f}
    \end{subfigure}
    \caption{Parameter analysis of $\lambda_p$ and $\lambda_f$.}  %
    \label{fig:lambda_analysis}
\end{figure}

\noindent\textbf{Sensitivity Analysis of Loss Hyper-parameters.}
The impact of the trade-off weights $\lambda_p$ and $\lambda_{f}$ for the auxiliary prototype loss $\mathcal{L}_{Proto}$ and the Fused Geometric Prototype Alignment loss $\mathcal{L}_{FGPA}$, respectively, is evaluated in Figure~\ref{fig:lambda_analysis}. The framework achieves the best performance in our search when $\lambda_p$ is set to 0.5, suggesting that an appropriate global prototype constraint stabilizes feature learning. Similarly, the highest mAP is obtained at $\lambda_{f} = 0.1$, indicating that moderate geometric alignment encourages cross-modal structural consistency. Overall, our method maintains robust performance across a range of these hyperparameters, verifying the stability of the \mbox{joint optimization strategy}.

\begin{table*}[htbp] %
\centering
\caption{Performance comparison on RGBNT201, MSVR310, and RGBNT100. The best and second-best results are marked in \textbf{bold} and \underline{underline}, respectively. The symbol $\dagger$ denotes CLIP-based methods and $*$ indicates ViT-based methods.}
\label{tab:para_comparison}

\setlength{\tabcolsep}{4pt}

\resizebox{\linewidth}{!}{
\begin{tabular}{c c c cccc cc cc}
\toprule
\multirow{2}{*}{\textbf{Methods}} & \multirow{2}{*}{\textbf{Params(M)}} & \multirow{2}{*}{\textbf{Publication}} & \multicolumn{4}{c}{\textbf{RGBNT201}} & \multicolumn{2}{c}{\textbf{MSVR310}} & \multicolumn{2}{c}{\textbf{RGBNT100}} \\
\cmidrule(lr){4-7} \cmidrule(lr){8-9} \cmidrule(lr){10-11}
 & & & \textbf{mAP} & \textbf{R-1} & \textbf{R-5} & \textbf{R-10} & \textbf{mAP} & \textbf{R-1} & \textbf{mAP} & \textbf{R-1} \\
\midrule

TOP-ReID$*$~\cite{wang2024topreid}    & 324.5 & AAAI24 & 72.3 & 76.6 & 84.7 & 89.4 & 35.9 & 44.6 & 81.2 & 96.4 \\
EDITOR$*$~\cite{zhang2024magic}       & 119.3 & CVPR24 & 66.5 & 68.3 & 81.1 & 88.2 & 39.0 & 49.3 & 82.1 & 96.4 \\
MambaPro$\dagger$~\cite{wang2025mambapro}     & 74.8 & AAAI25 & 78.9 & 83.4 & 89.8 & 91.9 & 47.0 & 56.5 & 83.9 & 94.7 \\
PromptMA$\dagger$~\cite{zhang2025prompt}     & 107.9 & TIP25 & 78.4 & 80.9 & 87.0 & 88.9 & \underline{55.2} & 64.5 & 85.3 & 97.4 \\
DeMo$\dagger$~\cite{wang2025demo}         & 98.8 & AAAI25 & 79.0 & 82.3 & 88.8 & 92.0 & 49.2 & 59.8 & 86.2 & \underline{97.6} \\
IDEA$\dagger$~\cite{wang2025idea}         & 91.7 & CVPR25 & 80.2 & 82.1 & 90.0 & 93.3 & 47.0 & 62.4 & 87.2 & 96.5 \\
MFRNet$\dagger$~\cite{feng2025mfrnet}       & 101.8 & ICML25 & 80.7 & 83.6 & \underline{91.9} & \underline{94.1} & 50.6 & 64.8 & \underline{88.2} & 97.4 \\
MDReID$\dagger$~\cite{feng2025mdreid}       & 87.2 & NeurIPS25 & \underline{82.1} & \underline{85.2} & 90.3 & 92.6 & 51.0 & 68.9 & 85.3 & 95.6 \\
Signal$\dagger$~\cite{liu2026signal}       & 91.2 & AAAI26 & 80.3 & \underline{85.2} & 91.4 & 93.7 & 53.6 & \underline{71.9} & 86.3 & \underline{97.6} \\
\textbf{LAMP$\dagger$} & 99.6 & \textbf{Ours} & \textbf{84.2} & \textbf{87.6} & \textbf{92.8} & \textbf{94.7} & \textbf{59.5} & \textbf{74.6} & \textbf{89.4} & \textbf{98.7} \\
\bottomrule
\end{tabular}}
\end{table*}
\noindent\textbf{Parameter and Performance Trade-off.}
To demonstrate that our performance gains do not rely on substantially larger architectures, we compare the trainable parameters and retrieval accuracy of LAMP against recent competitive methods in Table~\ref{tab:para_comparison}. While earlier models such as TOP-ReID require a large number of parameters, LAMP achieves strong performance with a compact size of 99.6M parameters. Compared with the recent text-guided baseline IDEA, our method introduces a modest parameter overhead of 7.9M. This increase leads to consistent performance gains across multiple benchmarks. Specifically, LAMP outperforms IDEA by 12.5\% in mAP and 12.2\% in Rank-1 on MSVR310, along with a 4.0\% mAP improvement on RGBNT201. These results indicate that the proposed language-modulated routing and geometry-consistent alignment improve multi-modal representation learning without relying on substantially larger architectures.

\begin{table*}[t] %
\centering
\caption{Performance of missing-modality settings on RGBNT201. ``M (X)'' means missing the X image modality.}
\label{tab:missing_modality}
\renewcommand{\arraystretch}{1.0} 
\resizebox{\linewidth}{!}{
\begin{tabular}{ccccccccccccccc}
\toprule
\multirow{2}{*}{\textbf{Methods}} & \multicolumn{2}{c}{\textbf{M (RGB)}} & \multicolumn{2}{c}{\textbf{M (NIR)}} & \multicolumn{2}{c}{\textbf{M (TIR)}} & \multicolumn{2}{c}{\textbf{M (RGB+NIR)}} & \multicolumn{2}{c}{\textbf{M (RGB+TIR)}} & \multicolumn{2}{c}{\textbf{M (NIR+TIR)}} & \multicolumn{2}{c}{\textbf{Average}} \\
\cmidrule(lr){2-3} \cmidrule(lr){4-5} \cmidrule(lr){6-7} \cmidrule(lr){8-9} \cmidrule(lr){10-11} \cmidrule(lr){12-13} \cmidrule(lr){14-15}
 & \textbf{mAP} & \textbf{R-1} & \textbf{mAP} & \textbf{R-1} & \textbf{mAP} & \textbf{R-1} & \textbf{mAP} & \textbf{R-1} & \textbf{mAP} & \textbf{R-1} & \textbf{mAP} & \textbf{R-1} & \textbf{mAP} & \textbf{R-1} \\
\midrule
TOP-ReID & 54.4 & 57.5 & 64.3 & 67.6 & 51.9 & 54.5 & 35.3 & 35.4 & 26.2 & 26.0 & 34.1 & 31.7 & 44.4 & 45.4 \\
DESANet & 54.1 & 55.1 & 65.0 & 67.3 & \underline{56.6} & \underline{56.6} & 35.7 & 38.2 & \underline{28.5} & \underline{28.8} & 34.2 & 29.8 & 45.7 & 46.0 \\
DeMo     & 63.3 & \underline{65.3} & \underline{72.6} & 75.7 & 56.2 & 54.1 & \underline{45.6} & \underline{46.5} & 26.3 & 24.9 & \textbf{40.3} & \textbf{38.5} & \underline{50.7} & \underline{50.8} \\
MFRNet & \underline{64.7} & 65.2 & 72.3 & \underline{76.1} & 51.6 & 49.5 & 41.4 & 43.4 & 27.3 & 27.9 & 37.2 & \underline{35.6} & 49.1 & 49.6 \\
\textbf{Ours} & \textbf{67.4} & \textbf{68.7} & \textbf{73.8} & \textbf{76.7} & \textbf{59.8} & \textbf{56.9} & \textbf{47.6} & \textbf{48.7} & \textbf{31.5} & \textbf{30.7} & \underline{38.0} & 34.6 & \textbf{53.0} & \textbf{52.7} \\
\bottomrule
\end{tabular}
}
\end{table*}
\noindent\textbf{Evaluation on Missing-Modality Scenarios for Multi-modal Person ReID.}
Aiming to further validate the robustness of LAMP under severe modality absence, we extend the missing-modality evaluation to the RGBNT201 dataset, yielding the quantitative results reported in Table~\ref{tab:missing_modality}. Compared with DeMo, our method improves the average results from 50.7\% to 53.0\% in mAP and from 50.8\% to 52.7\% in Rank-1. Although DeMo remains stronger under the M(NIR+TIR) setting, the overall results demonstrate that our language-modulated routing effectively shifts attention toward available modalities and improves robustness under severe modality absence, without requiring specialized feature imputation modules.

\FloatBarrier
\subsection{Additional Analyses of Language Guidance}
\label{sec:language_controls}

\noindent\textbf{Robustness to Caption Sources.}
To evaluate the sensitivity of language guidance to caption generation, we compare descriptions from IDEA~\cite{wang2025idea} with the higher-quality descriptions generated by NEXT~\cite{li2025next} on MSVR310, as reported in Table~\ref{tab:caption_source}. LAMP achieves 59.5\% mAP with IDEA descriptions and 64.4\% with NEXT descriptions, outperforming IDEA under both caption sources. These results show that our routing and alignment can effectively exploit semantic priors from \mbox{different description pipelines}.

\begin{table}[htbp]
\centering
\caption{Comparison of caption sources on MSVR310.}
\label{tab:caption_source}
\setlength{\tabcolsep}{10pt}
\begin{tabular}{llrrrr}
\toprule
Method & Caption source & mAP & R-1 & R-5 & R-10 \\
\midrule
IDEA & IDEA & 47.2 & 64.8 & 79.9 & 86.1 \\
IDEA & NEXT & 49.1 & 62.9 & 78.5 & 85.6 \\
LAMP & IDEA & 59.5 & 74.6 & 86.8 & \textbf{92.9} \\
LAMP & NEXT & \textbf{64.4} & \textbf{77.2} & \textbf{89.2} & \textbf{92.9} \\
\bottomrule
\end{tabular}
\end{table}

\noindent\textbf{Sensitivity to Image--Text Mismatch.}
To examine the effect of inaccurate semantic guidance, we randomly shuffle different proportions of the training captions across identities while keeping the evaluation setting unchanged. In the no-text setting, encoded textual features are set to zero during training and inference. Table~\ref{tab:text_mismatch} reports the results on all three benchmarks. Correctly matched text yields the best performance for LAMP, which consistently outperforms IDEA under the same text setting. Increasing the mismatch ratio generally reduces retrieval accuracy. On MSVR310, an 80\% mismatch reduces LAMP to 48.6\% mAP, below the 50.2\% obtained without text. This indicates that accurate image--text correspondence is important for effective semantic guidance, while severely mismatched descriptions can impair visual representation learning.

\begin{table}[htbp]
\centering
\caption{Effect of training caption mismatch.}
\label{tab:text_mismatch}
\setlength{\tabcolsep}{8pt}
\begin{tabular}{llcccccc}
\toprule
\multirow{2}{*}{Method} & \multirow{2}{*}{Text setting} & \multicolumn{2}{c}{RGBNT201} & \multicolumn{2}{c}{RGBNT100} & \multicolumn{2}{c}{MSVR310} \\
\cmidrule(lr){3-4} \cmidrule(lr){5-6} \cmidrule(lr){7-8}
 & & mAP & Rank-1 & mAP & Rank-1 & mAP & Rank-1 \\
\midrule
LAMP & Correctly matched & 84.2 & 87.6 & 89.4 & 98.7 & 59.5 & 74.6 \\
LAMP & 50\% shuffled & 82.0 & 85.8 & 88.1 & 97.5 & 53.1 & 70.7 \\
LAMP & 80\% shuffled & 81.5 & 84.6 & 87.1 & 97.0 & 48.6 & 67.5 \\
LAMP & No text & 78.5 & 82.1 & 87.6 & 96.4 & 50.2 & 66.3 \\
\midrule
IDEA & Correctly matched & 79.3 & 81.5 & 86.3 & 95.6 & 47.2 & 64.8 \\
IDEA & 50\% shuffled & 78.6 & 78.6 & 84.8 & 94.8 & 46.0 & 61.1 \\
IDEA & 80\% shuffled & 77.5 & 78.5 & 83.1 & 94.1 & 45.4 & 60.6 \\
IDEA & No text & 77.9 & 77.5 & 83.4 & 94.0 & 46.2 & 61.3 \\
\bottomrule
\end{tabular}
\end{table}

\Needspace{12\baselineskip}
\noindent\textbf{Routing under Controlled RGB Degradation.}
To analyze routing responses to visual degradation, we introduce Gaussian noise into the RGB inputs of RGBNT201 at inference while keeping NIR, TIR, and textual inputs fixed. Table~\ref{tab:rgb_noise} reports the mean RGB routing weight under increasing noise levels. As the noise standard deviation increases from 0 to 0.25, the mean RGB weight decreases from 0.3599 to 0.3277. This trend supports the ability of LMDR to adjust modality contributions in response to changing visual quality under fixed semantic guidance.

\begin{table}[htbp]
\centering
\caption{Mean RGB routing weight under controlled RGB noise on RGBNT201.}
\label{tab:rgb_noise}
\setlength{\tabcolsep}{12pt}
\begin{tabular}{lcccc}
\toprule
Noise standard deviation & 0 & 0.05 & 0.15 & 0.25 \\
\midrule
Mean RGB weight & 0.3599 & 0.3552 & 0.3363 & 0.3277 \\
\bottomrule
\end{tabular}
\end{table}

\FloatBarrier
\subsection{Visualization Results}
\begin{figure}[!htbp] %
    \centering
    \begin{subfigure}[b]{0.49\textwidth}
        \centering
        \includegraphics[width=\linewidth]{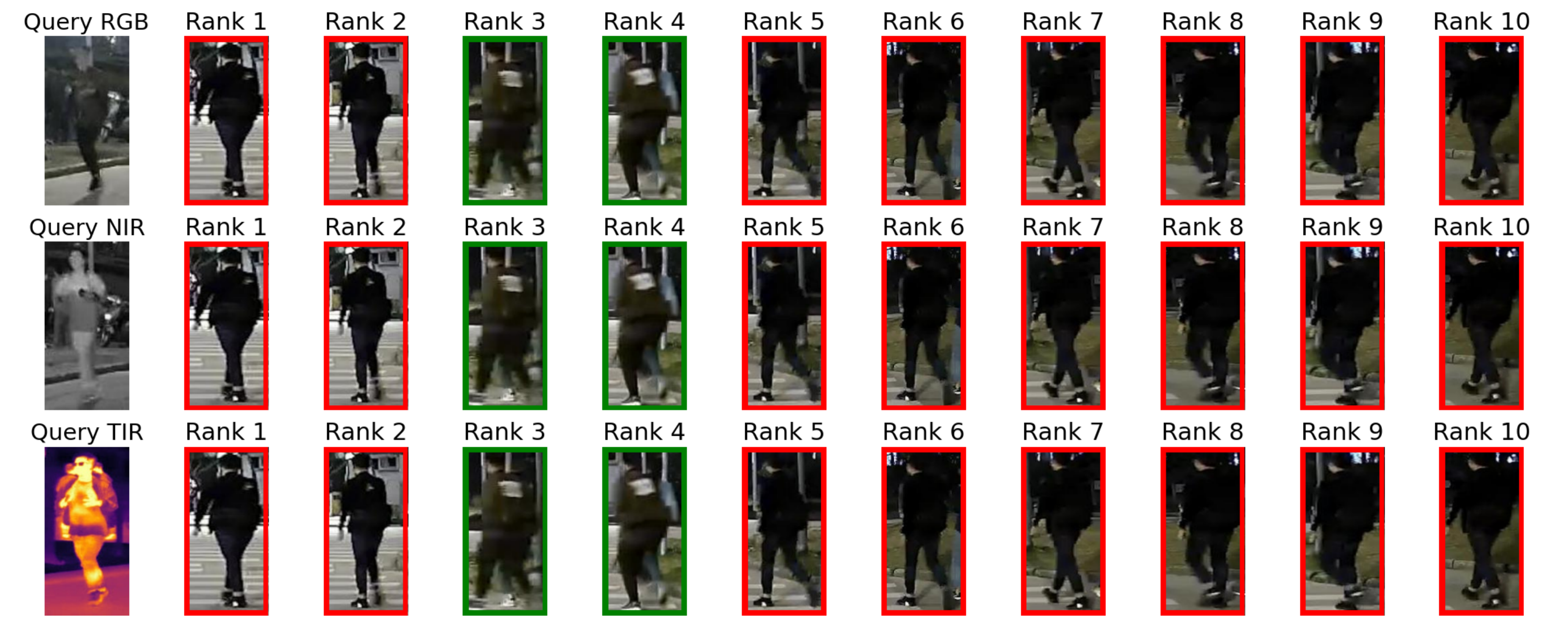} \\ \vspace{2pt}
        \includegraphics[width=\linewidth]{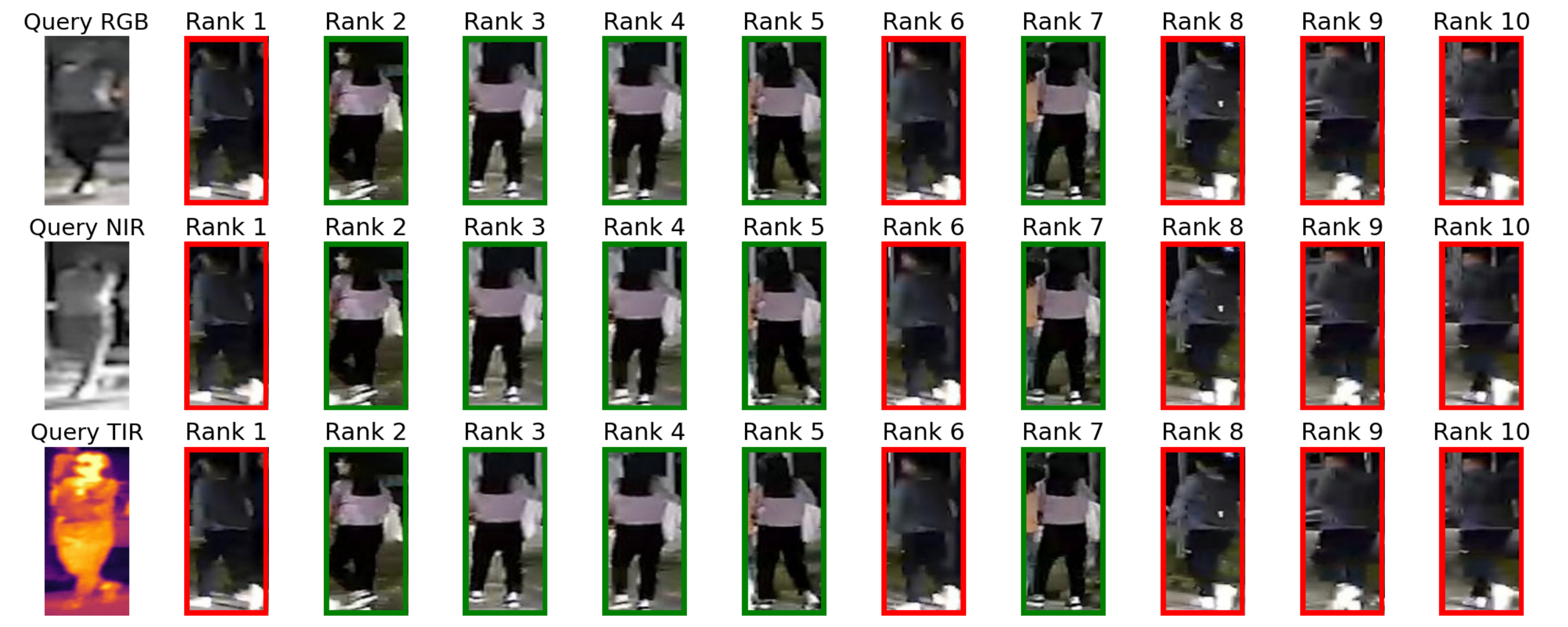}
        \caption{Baseline}
        \label{fig:rank10_a}
    \end{subfigure}
    \hfill %
    \begin{subfigure}[b]{0.49\textwidth}
        \centering
        \includegraphics[width=\linewidth]{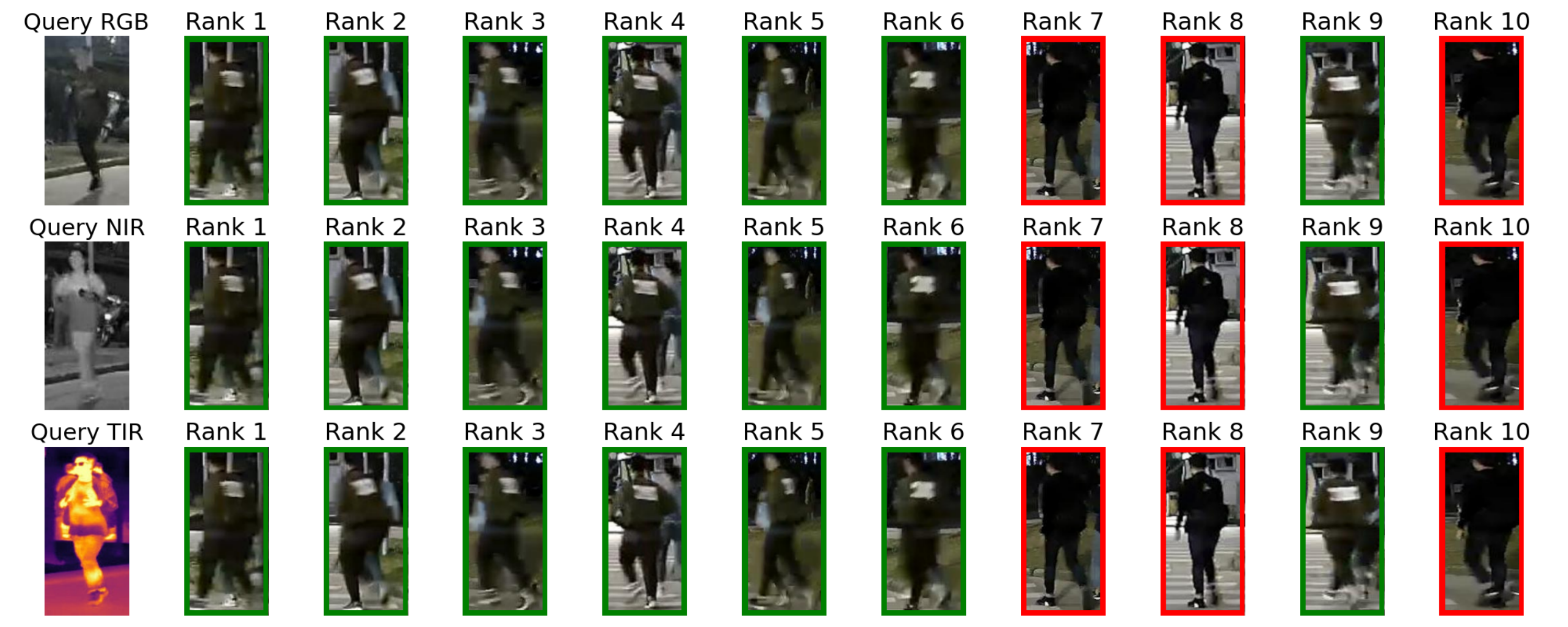} \\ \vspace{2pt}
        \includegraphics[width=\linewidth]{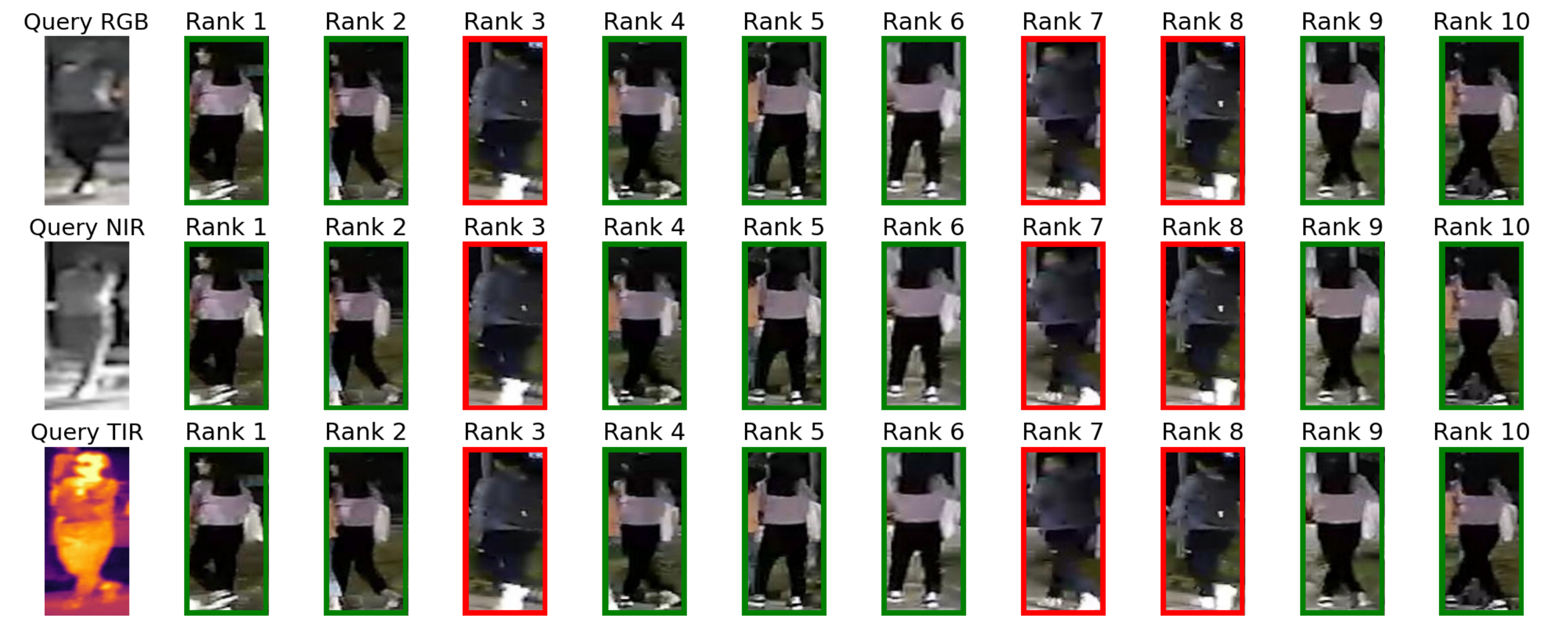}
        \caption{Baseline + SAFE}
        \label{fig:rank10_b}
    \end{subfigure}

    \vspace{8pt} %

    \begin{subfigure}[b]{0.49\textwidth}
        \centering
        \includegraphics[width=\linewidth]{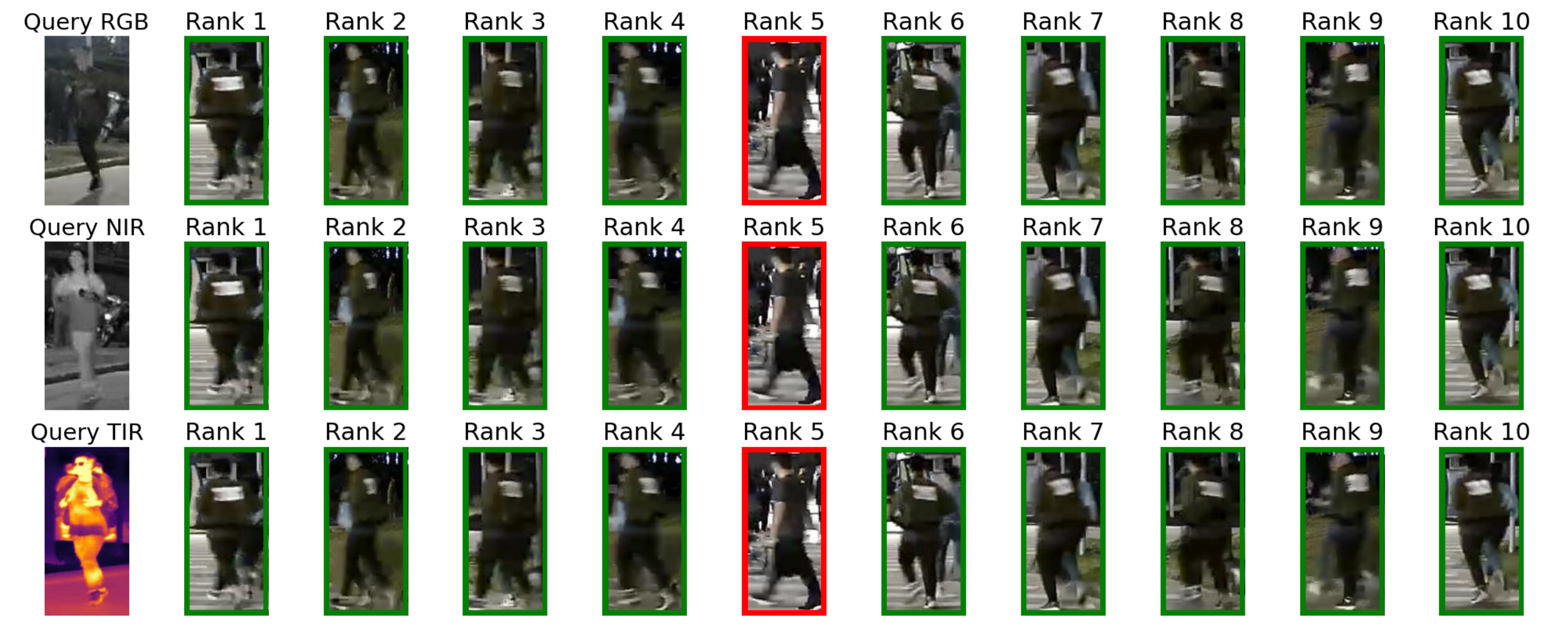} \\ \vspace{2pt}
        \includegraphics[width=\linewidth]{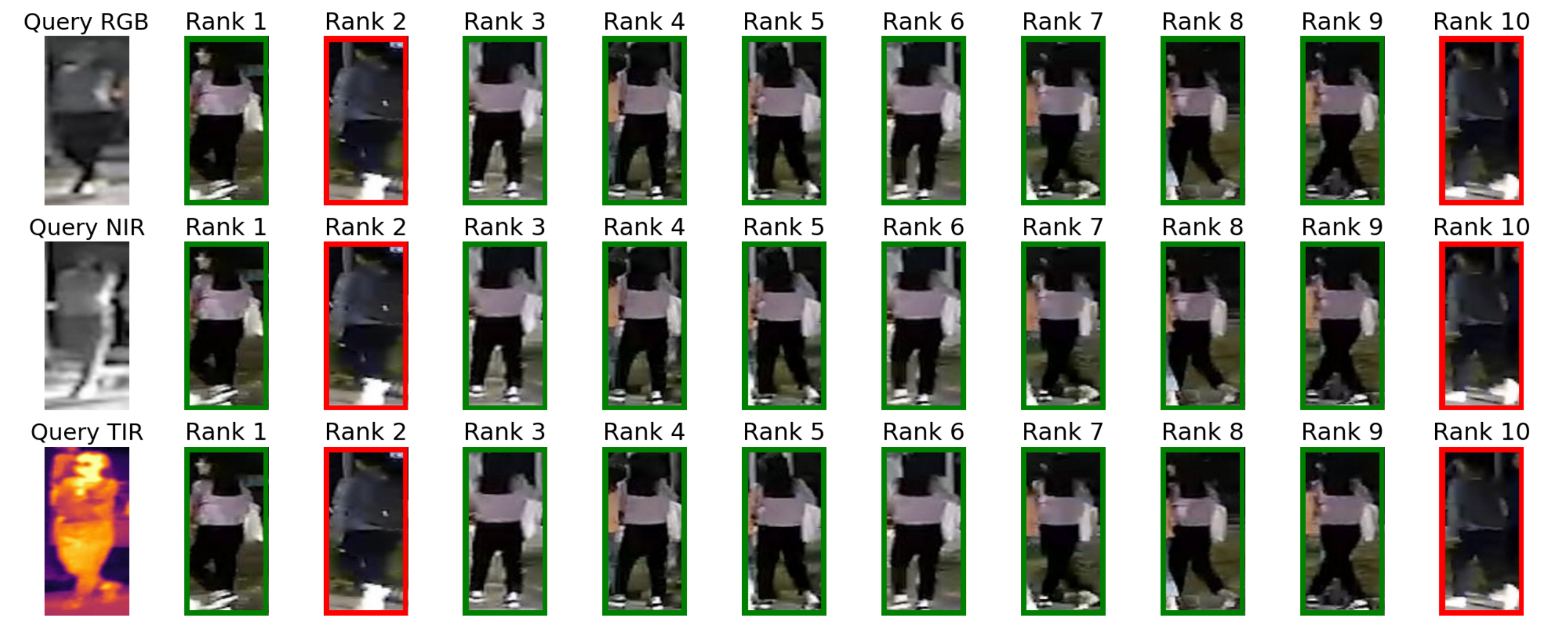}
        \caption{Baseline + SAFE + LMDR}
        \label{fig:rank10_c}
    \end{subfigure}
    \hfill
    \begin{subfigure}[b]{0.49\textwidth}
        \centering
        \includegraphics[width=\linewidth]{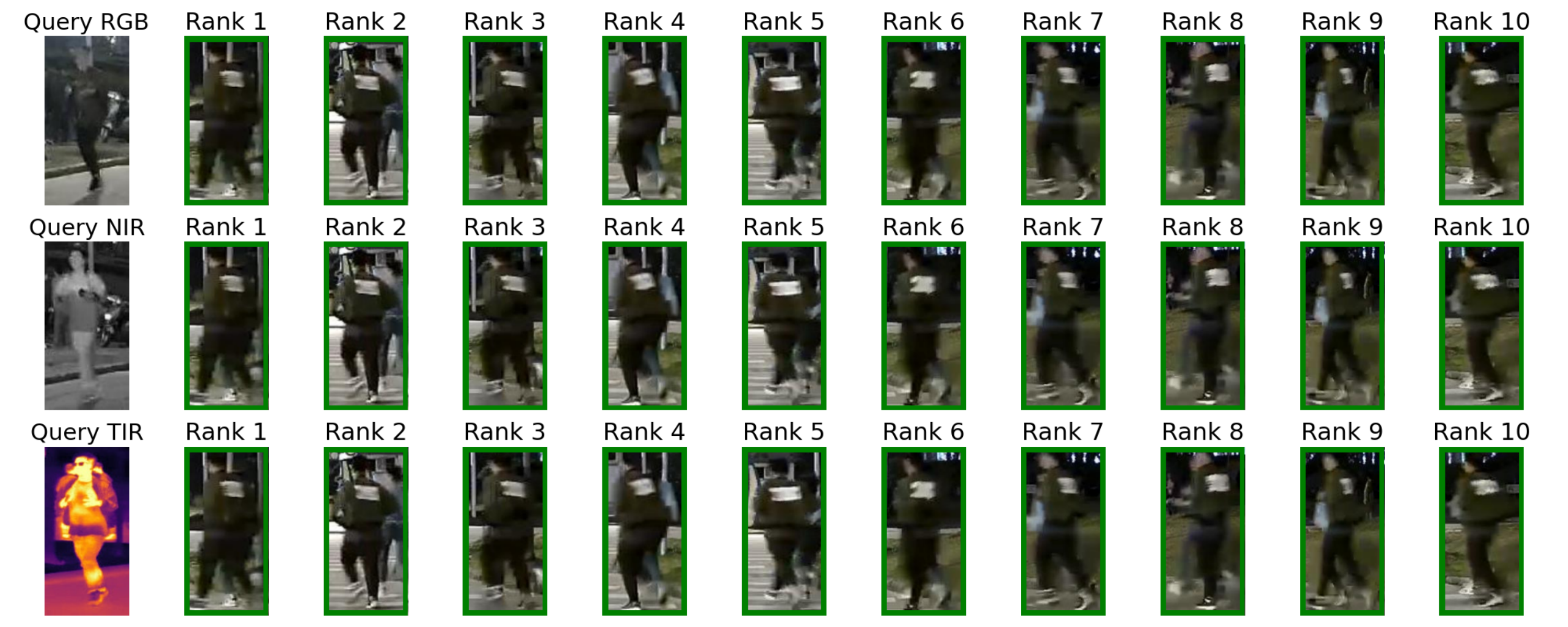} \\ \vspace{2pt}
        \includegraphics[width=\linewidth]{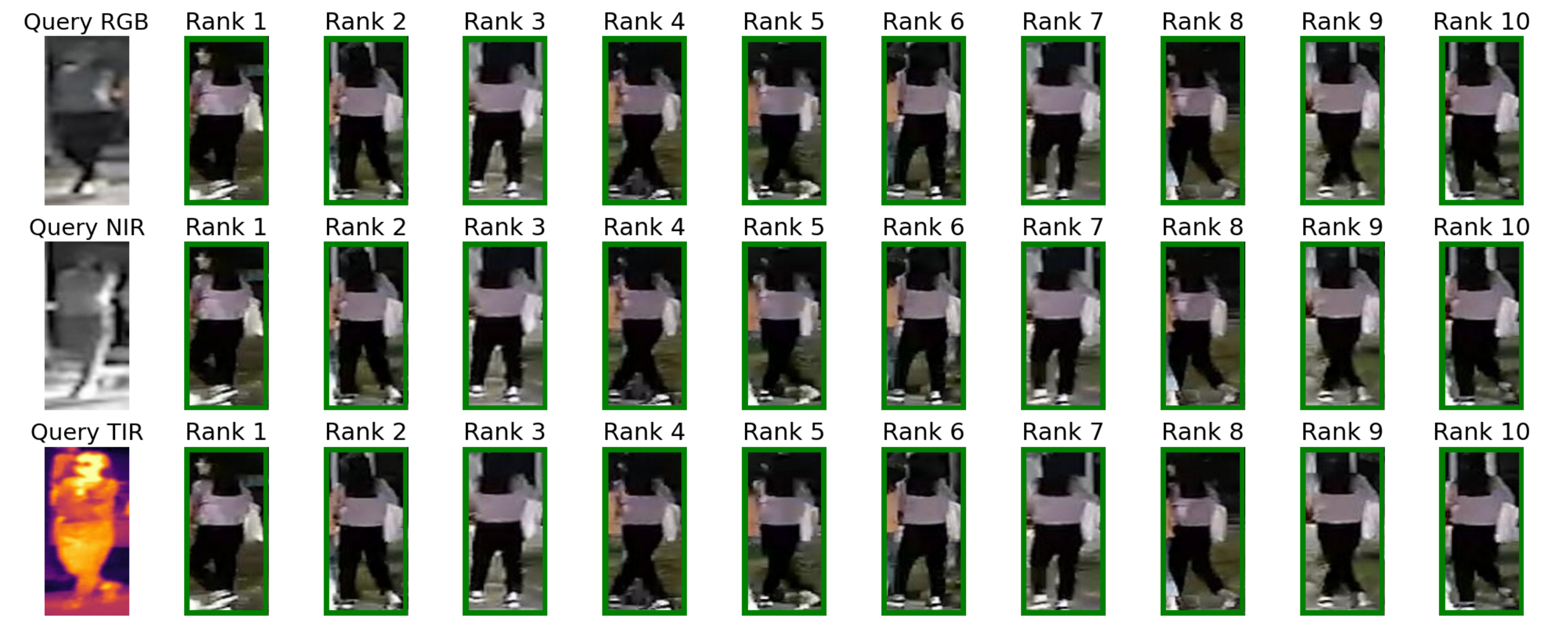}
        \caption{LAMP}
        \label{fig:rank10_d}
    \end{subfigure}
    \caption{Qualitative visualization of Rank-10 retrieval results to illustrate the step-by-step effectiveness of our proposed components. The leftmost images denote the query samples, followed by the top 10 retrieved candidates. Bounding boxes in green and red indicate true positive and \mbox{false positive matches, respectively}.}
    \label{fig:ablation_rank10}
\end{figure}

\noindent\textbf{Visualization of Top-10 Retrieved Results.} 
To qualitatively validate the step-by-step effectiveness of our components, we visualize the Rank-10 retrieval results across different module configurations, as seen in Figure~\ref{fig:ablation_rank10}. The baseline model exhibits vulnerability to dynamic modality degradation, frequently retrieving false positives. The addition of the SAFE module introduces fine-grained semantic cues to mitigate initial visual ambiguity. Building upon this, LMDR utilizes textual priors as stable control signals for dynamic routing, mitigating the unreliability of purely visual self-evaluation in degraded environments. Finally, the integration of FGPA enforces geometric consistency across heterogeneous spaces. By matching the macroscopic identity topology rather than forcing rigid point-wise overlaps, it prevents discriminative structures from being distorted by degraded spectra. This progressive refinement visually supports the robustness of our framework to secure \mbox{robust cross-modal matches}.

\FloatBarrier

\begin{figure}[!htbp]
    \centering
    
    \begin{minipage}[c]{0.04\textwidth}
        (a)
    \end{minipage}%
    \begin{minipage}[c]{0.48\textwidth}
        \centering
        \small \textbf{IDEA} \\[2pt] %
        \includegraphics[width=\linewidth]{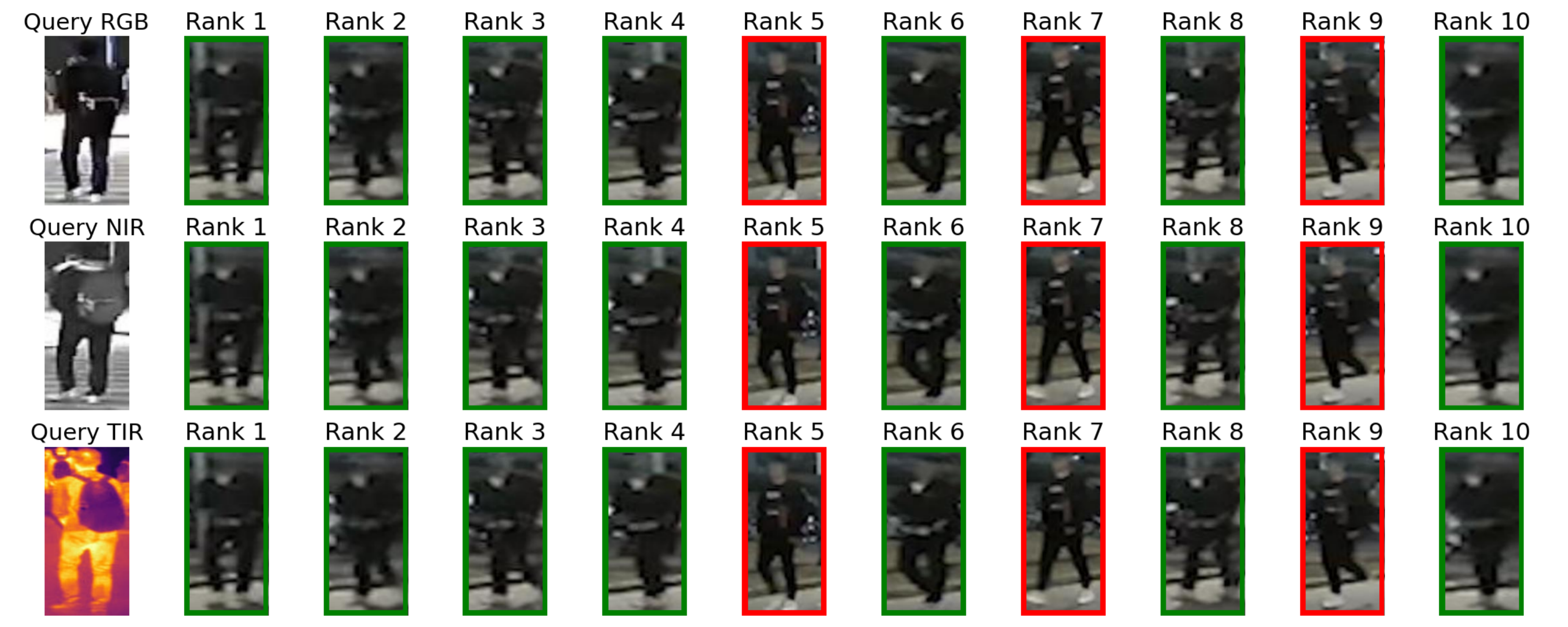} \\ \vspace{2pt}
        \includegraphics[width=\linewidth]{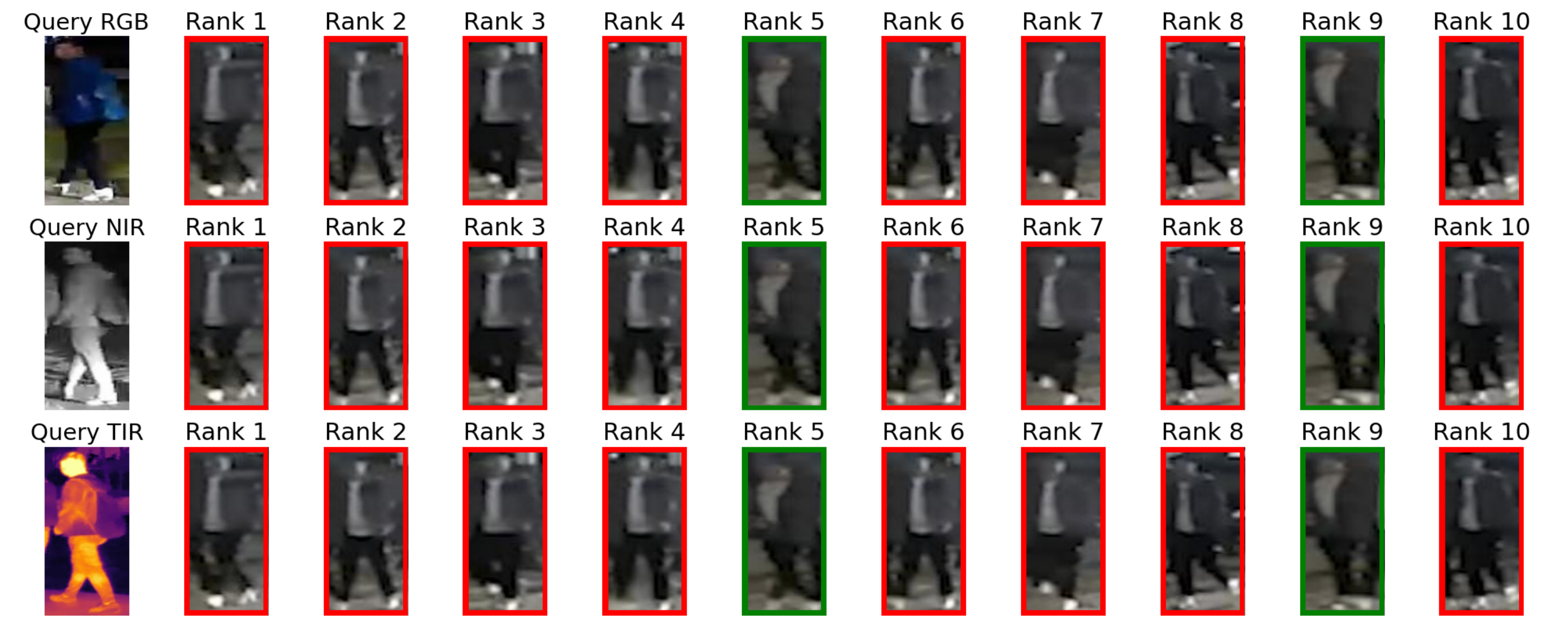}
    \end{minipage}\hfill
    \begin{minipage}[c]{0.48\textwidth}
        \centering
        \small \textbf{LAMP (Ours)} \\[2pt] %
        \includegraphics[width=\linewidth]{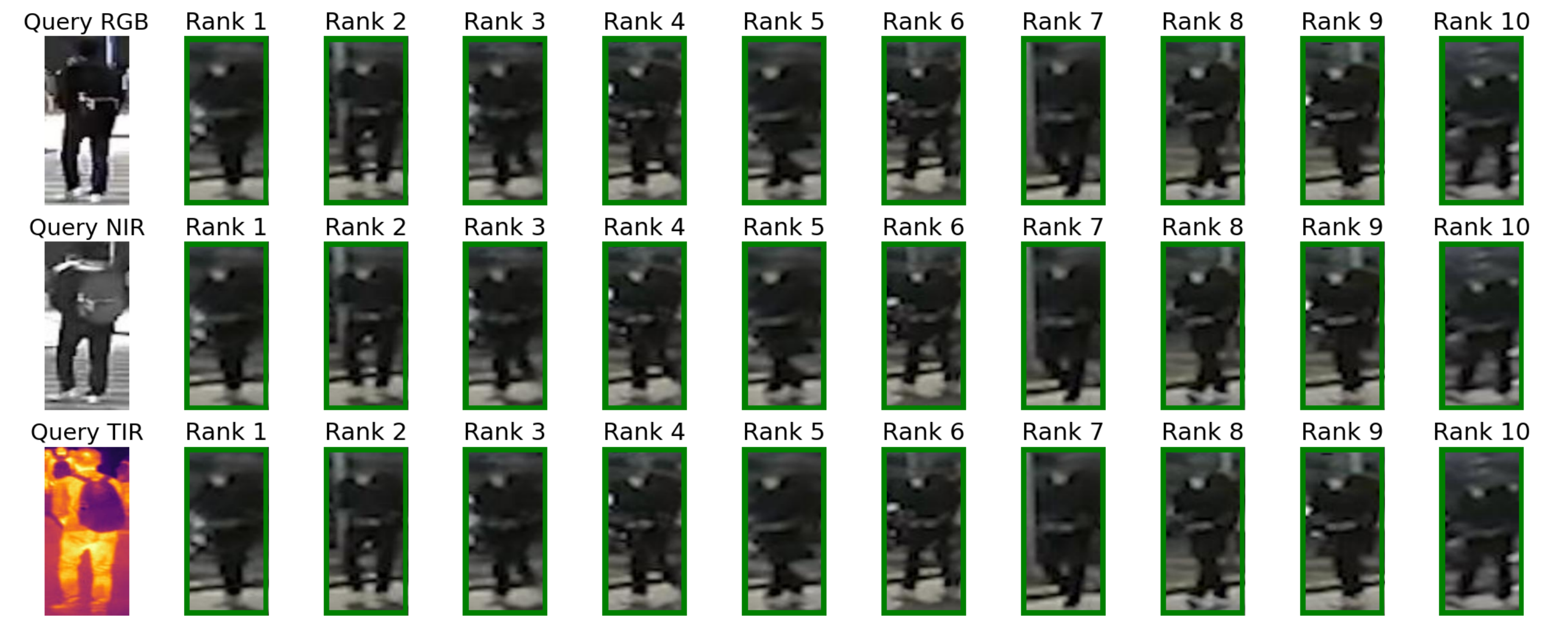} \\ \vspace{2pt}
        \includegraphics[width=\linewidth]{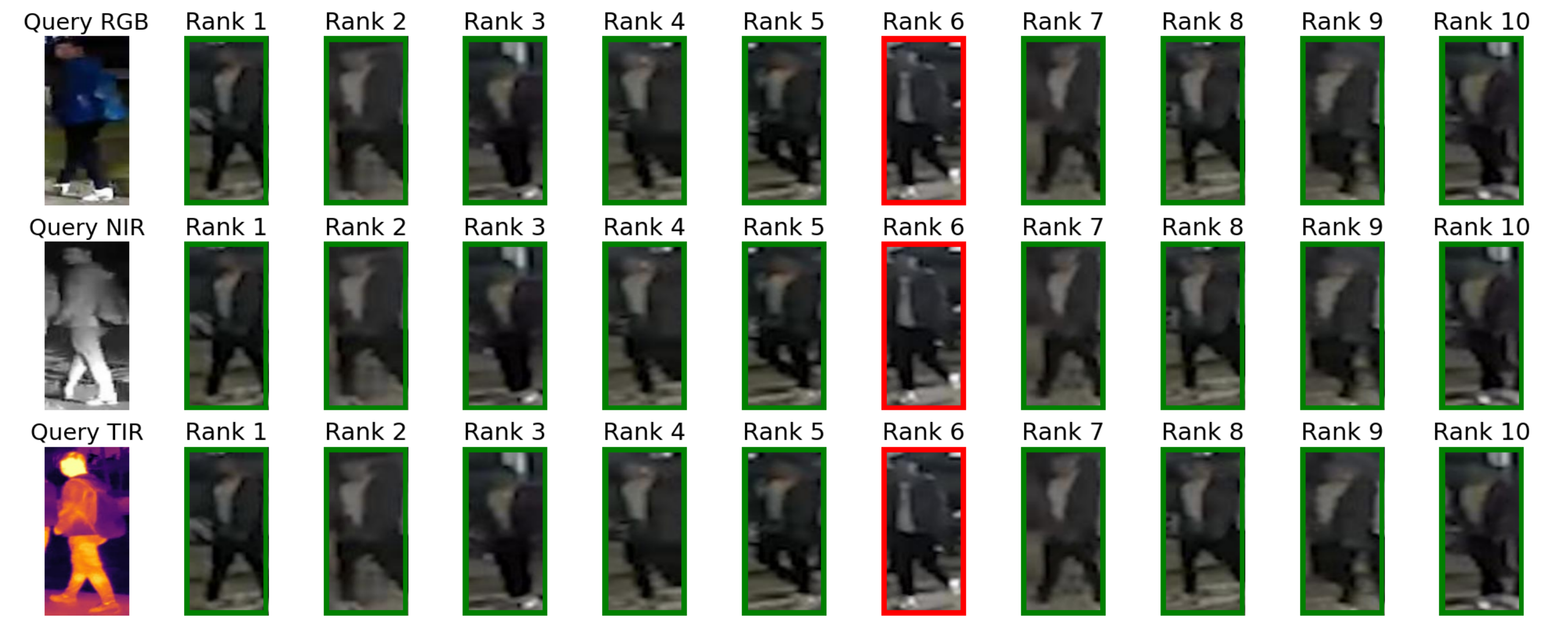}
    \end{minipage}

    \vspace{8pt} %

    \begin{minipage}[c]{0.04\textwidth}
        (b)
    \end{minipage}%
    \begin{minipage}[c]{0.48\textwidth}
        \centering
        \includegraphics[width=\linewidth]{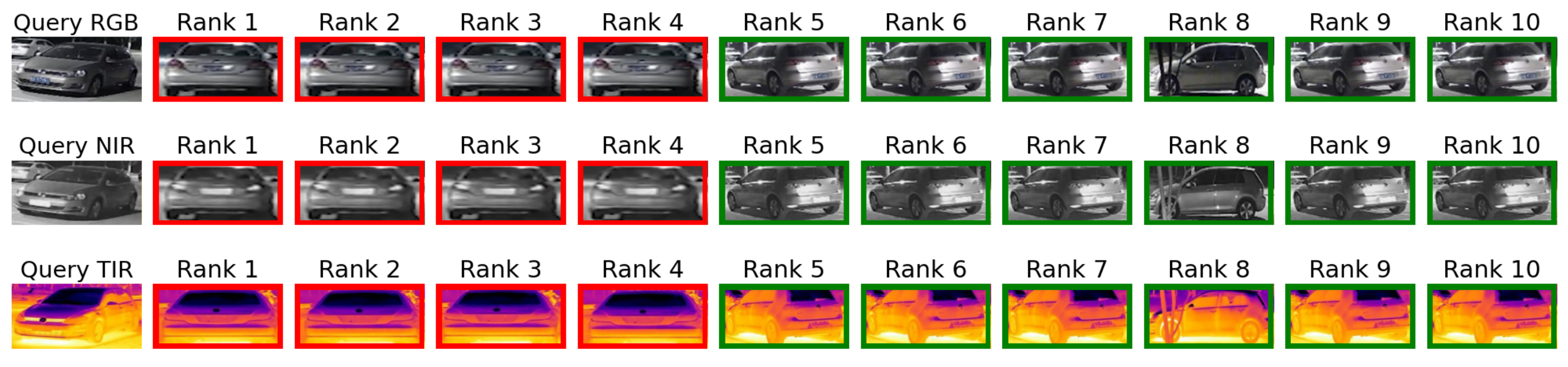} \\ \vspace{2pt}
        \includegraphics[width=\linewidth]{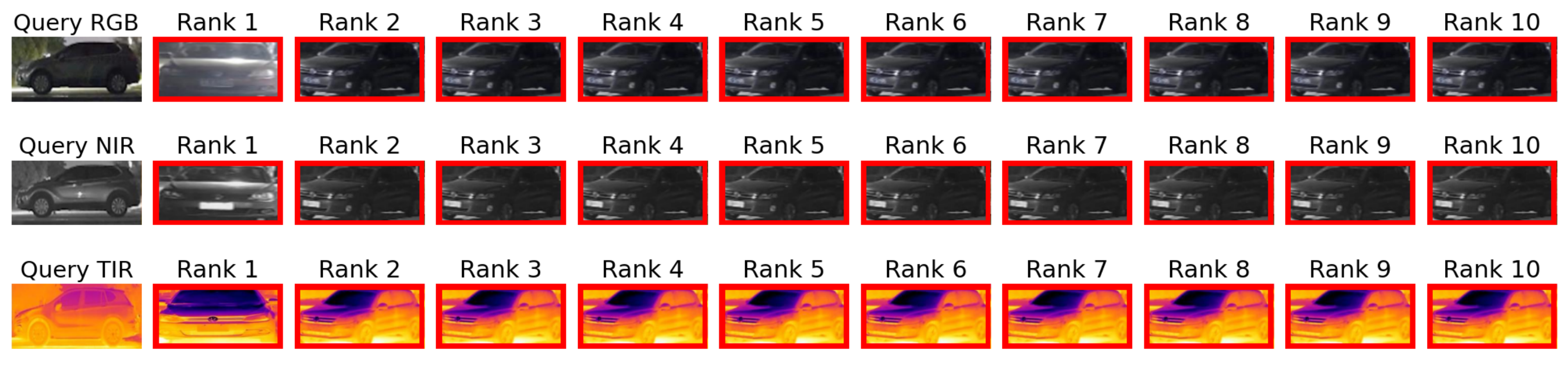}
    \end{minipage}\hfill
    \begin{minipage}[c]{0.48\textwidth}
        \centering
        \includegraphics[width=\linewidth]{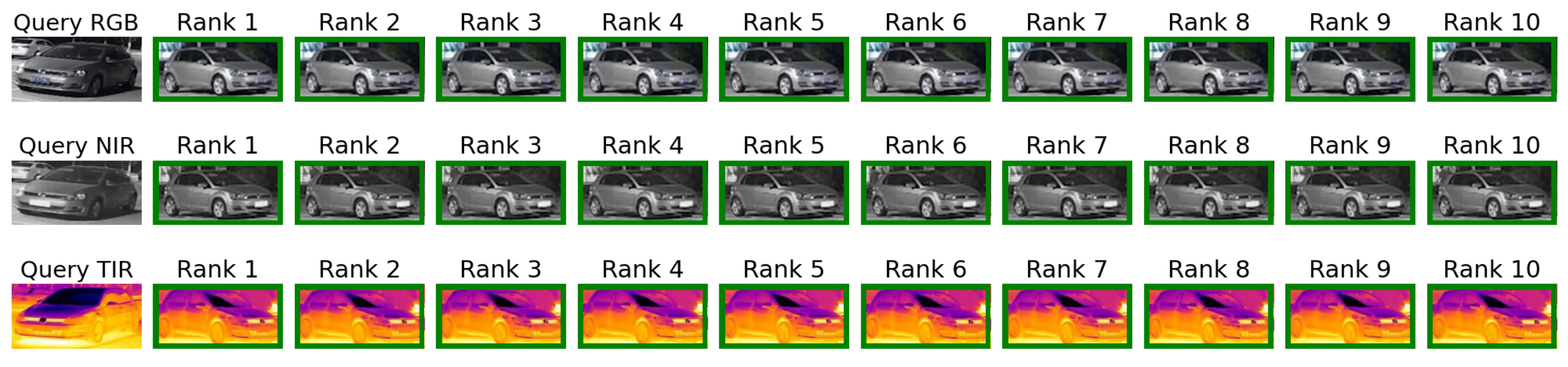} \\ \vspace{2pt}
        \includegraphics[width=\linewidth]{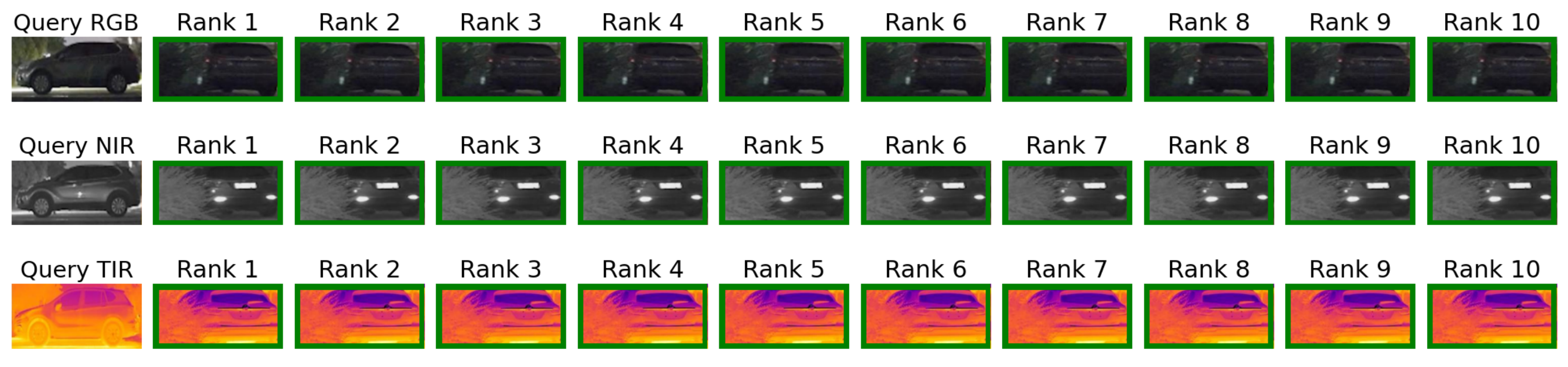}
    \end{minipage}

    \vspace{8pt} %

    \begin{minipage}[c]{0.04\textwidth}
        (c)
    \end{minipage}%
    \begin{minipage}[c]{0.48\textwidth}
        \centering
        \includegraphics[width=\linewidth]{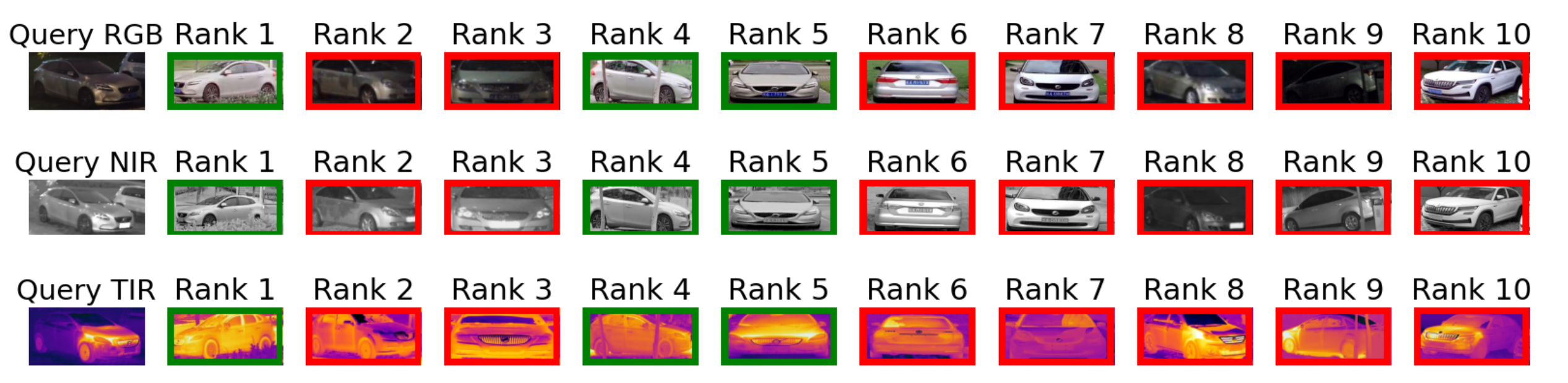} \\ \vspace{2pt}
        \includegraphics[width=\linewidth]{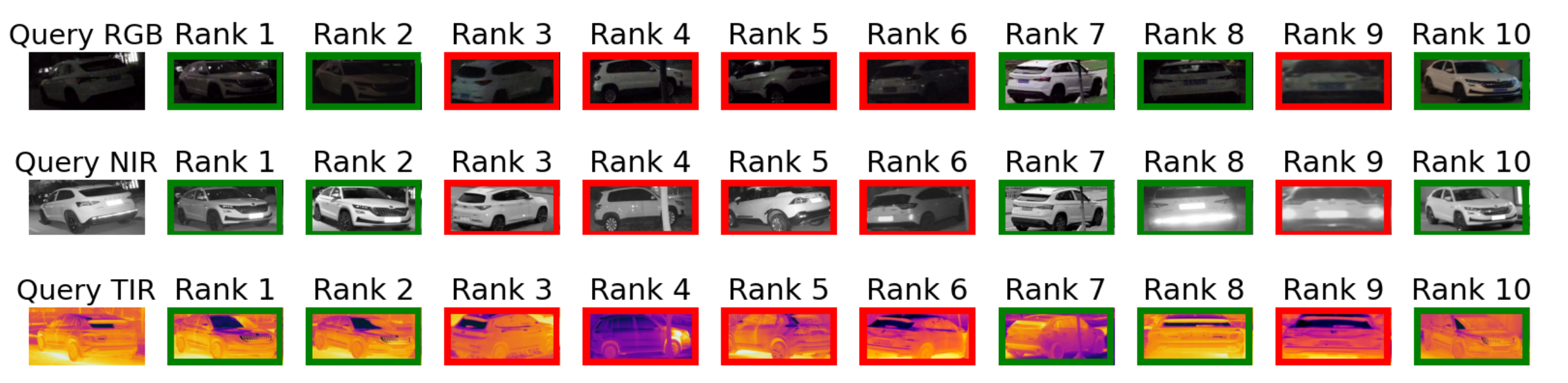}
    \end{minipage}\hfill
    \begin{minipage}[c]{0.48\textwidth}
        \centering
        \includegraphics[width=\linewidth]{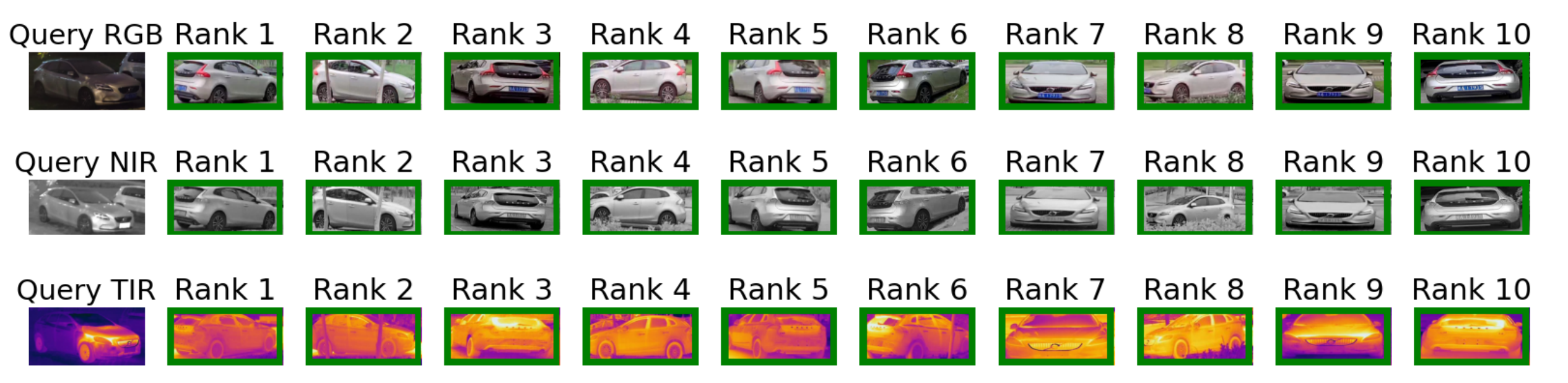} \\ \vspace{2pt}
        \includegraphics[width=\linewidth]{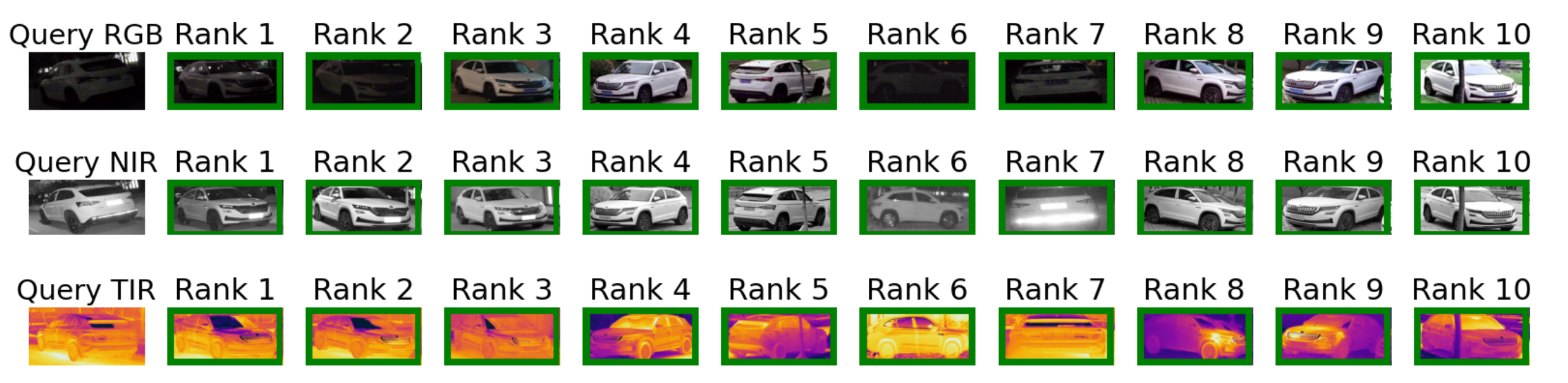}
    \end{minipage}

    \caption{Qualitative comparison of Rank-10 retrieval results between the IDEA model and our proposed LAMP framework. The evaluations are conducted across three representative multi-modal benchmarks: (a) RGBNT201, (b) RGBNT100, and (c) MSVR310.}
    \label{fig:rank10_comparison}
\end{figure}

\noindent\textbf{Rank List Comparison with IDEA.}
Seeking to intuitively illustrate how our framework more effectively exploits semantic priors, we present a qualitative rank list comparison between LAMP and the IDEA baseline on challenging queries, as shown in Figure~\ref{fig:rank10_comparison}. Although both methods utilize the exact same textual descriptions, LAMP consistently retrieves more true positive matches in these examples. This suggests that our framework exploits semantic priors more effectively to resolve complex multi-modal ambiguities.

\FloatBarrier

\begin{figure*}[ht]
    \centering
    \includegraphics[width=1.0\linewidth]{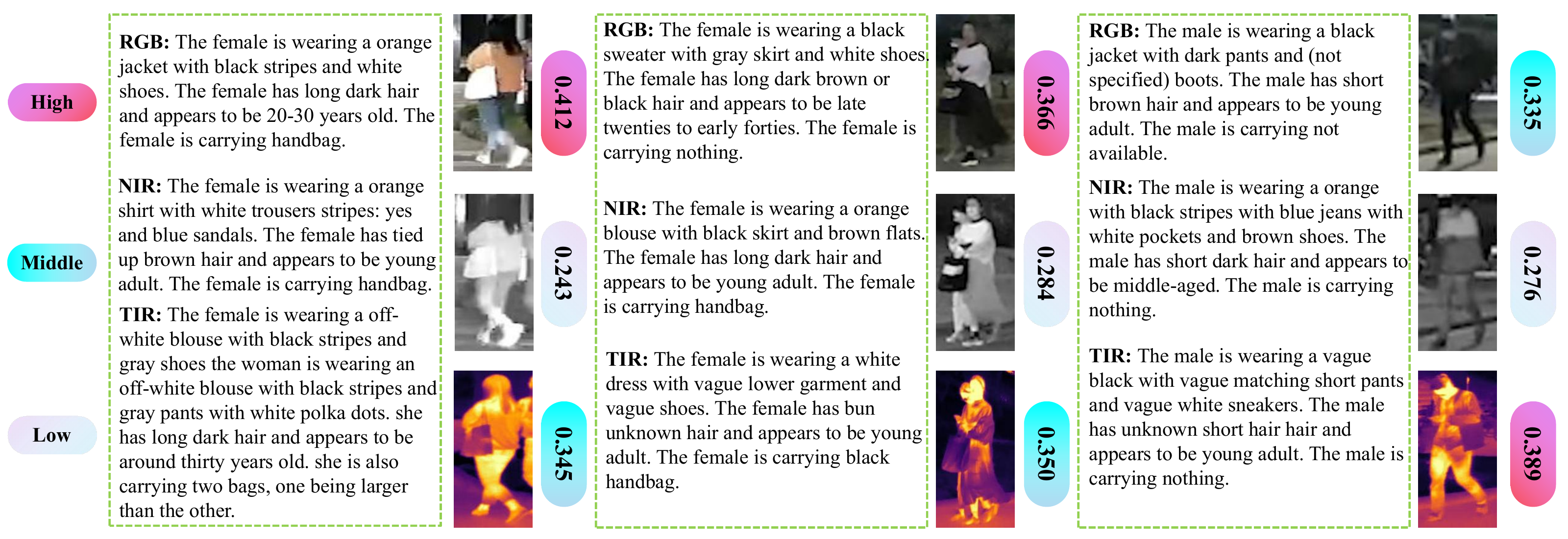}
    \vspace{2ex}  %
    \includegraphics[width=1.0\linewidth]{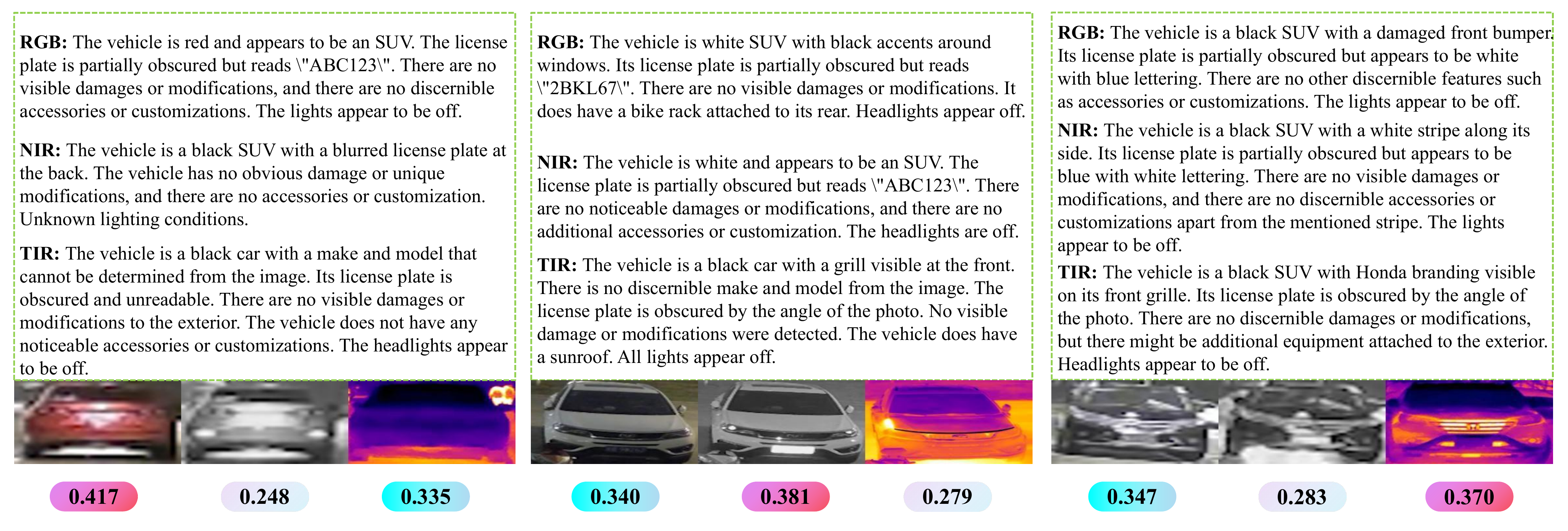}  %
    \caption{Visualization of Dynamic Modality Weights on RGBNT201 and RGBNT100.}
    \label{fig:weight_201}
\end{figure*}

\noindent\textbf{Visualization of Dynamic Modality Weights.}
To examine how our language-modulated routing responds to varying modality quality, representative adaptive fusion weights are visualized in Figure~\ref{fig:weight_201}. The examples suggest that the model tends to emphasize the modality with clearer visual evidence in each scenario, and shifts its focus when another modality becomes more informative under changing environmental conditions. These examples suggest that language-modulated routing can adaptively adjust the relative importance of modalities across different scenes.

\FloatBarrier
\Needspace{18\baselineskip}
\subsection{Limitations and Future Work}
\noindent
While our proposed LAMP framework shows strong robustness in multi-modal object Re-Identification, it still has certain limitations. Achieving peak retrieval performance relies on modality-specific textual descriptions to guide dynamic routing, and deploying the full pipeline on unannotated datasets introduces semantic preprocessing overhead. Imperfect annotations may compromise the reliability of semantic supervision~\cite{koutnnls}. The framework does not explicitly model text reliability, and the caption-source and mismatch experiments show that the quality of semantic inputs can affect retrieval performance. In addition, our evaluation focuses on benchmarks with visible, near-infrared, and thermal infrared modalities. Generalization to larger datasets and more heterogeneous modality combinations remains to be explored. Although prototype-level alignment improves efficiency, entropic optimal transport remains more expensive than conventional point-wise metric learning. Future work will investigate lightweight text generation and reliability-aware semantic guidance, together with more efficient geometric alignment, to improve robustness and scalability \mbox{in complex scenarios}.

\newpage
\begingroup
\let\checklistitem\item
\makeatletter
\renewcommand{\item}{\@ifnextchar[{\checklistitem}{\Needspace{15\baselineskip}\checklistitem}}
\makeatother
\section*{NeurIPS Paper Checklist}

\begin{enumerate}

\item {\bf Claims}
    \item[] Question: Do the main claims made in the abstract and introduction accurately reflect the paper's contributions and scope?
    \item[] Answer: \answerYes{} %
    \item[] Justification: We clearly state our motivation, the proposed LAMP framework, and its contributions in Section 1. The scope of our multi-modal ReID task is accurately described, and all claims are supported by our experimental results.

\item {\bf Limitations}
    \item[] Question: Does the paper discuss the limitations of the work performed by the authors?
    \item[] Answer: \answerYes{} %
    \item[] Justification: We have included a dedicated discussion on the limitations of our method in the Supplementary Material.

\item {\bf Theory assumptions and proofs}
    \item[] Question: For each theoretical result, does the paper provide the full set of assumptions and a complete (and correct) proof?
    \item[] Answer: \answerYes{} %
    \item[] Justification: The Supplementary Material provides an objective-value stability result for FGPA under bounded perturbations of normalized prototypes, together with its assumptions and complete proof.

\item {\bf Experimental result reproducibility}
    \item[] Question: Does the paper fully disclose all the information needed to reproduce the main experimental results of the paper to the extent that it affects the main claims and/or conclusions of the paper (regardless of whether the code and data are provided or not)?
    \item[] Answer: \answerYes{} %
    \item[] Justification: We provide comprehensive details regarding dataset usage, evaluation protocols, and network architecture. Detailed instructions for reproducing the experiments are documented in Section 4.2.

\item {\bf Open access to data and code}
    \item[] Question: Does the paper provide open access to the data and code, with sufficient instructions to faithfully reproduce the main experimental results, as described in supplemental material?
    \item[] Answer: \answerNo{} %
    \item[] Justification: The code is currently being refactored and will be fully open-sourced upon acceptance.

\item {\bf Experimental setting/details}
    \item[] Question: Does the paper specify all the training and test details (e.g., data splits, hyperparameters, how they were chosen, type of optimizer) necessary to understand the results?
    \item[] Answer: \answerYes{} %
    \item[] Justification: All training details, including data augmentation strategies, learning rates, batch sizes, the momentum coefficient, and the use of the Adam optimizer, are explicitly specified in Section 4.2.

\item {\bf Experiment statistical significance}
    \item[] Question: Does the paper report error bars suitably and correctly defined or other appropriate information about the statistical significance of the experiments?
    \item[] Answer: \answerNo{} %
    \item[] Justification: Following prior multi-modal ReID evaluations, we report mAP and Rank-k metrics on fixed test sets. Additional evaluations cover multiple datasets and missing-modality scenarios.

\item {\bf Experiments compute resources}
    \item[] Question: For each experiment, does the paper provide sufficient information on the computer resources (type of compute workers, memory, time of execution) needed to reproduce the experiments?
    \item[] Answer: \answerYes{} %
    \item[] Justification: We explicitly state the software framework (PyTorch) and the hardware compute resources (a single NVIDIA GeForce RTX 4090 GPU) utilized for our experiments in Section 4.2.
    
\item {\bf Code of ethics}
    \item[] Question: Does the research conducted in the paper conform, in every respect, with the NeurIPS Code of Ethics \url{https://neurips.cc/public/EthicsGuidelines}?
    \item[] Answer: \answerYes{} %
    \item[] Justification: Our research strictly conforms to the NeurIPS Code of Ethics. We utilize publicly available, standard academic datasets and do not engage in any activities that violate ethical guidelines.

\item {\bf Broader impacts}
    \item[] Question: Does the paper discuss both potential positive societal impacts and negative societal impacts of the work performed?
    \item[] Answer: \answerNA{} %
    \item[] Justification: We do not explicitly discuss broader societal impacts due to space constraints. While ReID technologies can be related to surveillance, our work focuses on foundational geometric alignment mechanisms for multi-modal feature extraction without targeting specific malicious deployments.

\item {\bf Safeguards}
    \item[] Question: Does the paper describe safeguards that have been put in place for responsible release of data or models that have a high risk for misuse (e.g., pre-trained language models, image generators, or scraped datasets)?
    \item[] Answer: \answerNA{} %
    \item[] Justification: Our paper does not release large-scale generative models, scraped datasets, or artifacts that inherently pose a high risk for direct malicious misuse requiring explicit technical safeguards.

\item {\bf Licenses for existing assets}
    \item[] Question: Are the creators or original owners of assets (e.g., code, data, models), used in the paper, properly credited and are the license and terms of use explicitly mentioned and properly respected?
    \item[] Answer: \answerYes{} %
    \item[] Justification: We properly cite the original papers that introduced the public benchmarks (RGBNT201, RGBNT100, MSVR310) and the pre-trained foundation models (CLIP) utilized in our framework.

\item {\bf New assets}
    \item[] Question: Are new assets introduced in the paper well documented and is the documentation provided alongside the assets?
    \item[] Answer: \answerNA{} %
    \item[] Justification: We do not introduce or release any novel datasets or asset collections in this paper; we solely rely on existing public benchmarks.

\item {\bf Crowdsourcing and research with human subjects}
    \item[] Question: For crowdsourcing experiments and research with human subjects, does the paper include the full text of instructions given to participants and screenshots, if applicable, as well as details about compensation (if any)? 
    \item[] Answer: \answerNA{} %
    \item[] Justification: This research does not involve crowdsourcing or any studies with human subjects.

\item {\bf Institutional review board (IRB) approvals or equivalent for research with human subjects}
    \item[] Question: Does the paper describe potential risks incurred by study participants, whether such risks were disclosed to the subjects, and whether Institutional Review Board (IRB) approvals (or an equivalent approval/review based on the requirements of your country or institution) were obtained?
    \item[] Answer: \answerNA{} %
    \item[] Justification: This paper does not conduct new human subject research that would require IRB approval.

\item {\bf Declaration of LLM usage}
    \item[] Question: Does the paper describe the usage of LLMs if it is an important, original, or non-standard component of the core methods in this research? Note that if the LLM is used only for writing, editing, or formatting purposes and does \emph{not} impact the core methodology, scientific rigor, or originality of the research, declaration is not required.
    \item[] Answer: \answerNA{} %
    \item[] Justification: We do not use LLMs as a core methodological component. We clarify in Section 4.1 that the textual descriptions utilized in our datasets were generated following the established text-augmentation protocols from prior academic work.

\end{enumerate}
\endgroup

\end{document}